\documentclass{article} 
\usepackage{iclr2027_conference,times}

\usepackage{amsmath,amsfonts,bm}

\def\eqref#1{equation~\ref{#1}}

\def\1{\bm{1}}

\DeclareMathAlphabet{\mathsfit}{\encodingdefault}{\sfdefault}{m}{sl}
\SetMathAlphabet{\mathsfit}{bold}{\encodingdefault}{\sfdefault}{bx}{n}

\usepackage{hyperref}
\usepackage{url}

\usepackage[table]{xcolor} 
\usepackage{soul}
\usepackage{multirow}
\usepackage{bbm}
\usepackage{amsfonts}
\usepackage{tikz}
\usepackage{bm}
\usepackage{wrapfig}
\usepackage{booktabs}
\usepackage{amsmath}
\usepackage{caption}

\usepackage{pifont}
\newcommand{\xmark}{\ding{55}}%

\usepackage{rotating}
\definecolor{softred}{RGB}{220, 70, 70}
\definecolor{softyellow}{HTML}{FFF59D}
\definecolor{2dcolor}{HTML}{FFF2CC}
\definecolor{3dcolor}{HTML}{FFFFFF}
\definecolor{clipfeat}{HTML}{DAA520}
\definecolor{vasdfeat}{HTML}{1A6566}
\definecolor{ashbox}{HTML}{F5F5F5}

\sethlcolor{softyellow} 

\usepackage{graphicx}

\title{Feed-forward Novel View Synthesis using Latent Representations for In-the-Wild Images}

\author{Jameel Hassan \& Vishal M. Patel \\
Johns Hopkins University \\
\texttt{\{jabduls2, vpatel36\}@jhu.edu} \\
}

\iclrfinalcopy 
\begin{document}

\maketitle

\begin{abstract}
Recent feed-forward models have shown promise for novel view synthesis (NVS) from unconstrained photo collections. However, existing training setups offer limited coverage of real-world appearance variation, transient occlusion, or diverse source-view configurations, while differences in evaluation protocols complicate comparisons. We introduce the Wild-NVS dataset and benchmark, curated from internet photo collections, with a sampling strategy that constructs source--target view sets using bidirectional covisibility, joint target coverage, and viewpoint diversity. The benchmark provides scene-level splits and fixed evaluation protocols across multiple source-view counts. We also propose Wild-NVS, a feed-forward model that synthesizes target views from latent representations. It combines bottlenecked appearance conditioning with a learned transient prediction head that guides source-feature suppression before decoding. Experiments on Wild-NVS and PhotoTourism demonstrate consistent improvements over existing deterministic feed-forward methods for in-the-wild NVS, with improved appearance modeling and reduced transient artifacts. Our models and dataset will be made public.
\end{abstract}

\section{Introduction}
Feed-forward novel view synthesis (NVS) enables rendering from sparse image collections without per-scene optimization. Recent methods either predict explicit 3D Gaussians~\citep{depthanything3,jiang2025anysplat} or synthesize target views directly from latent representations~\citep{jin2024lvsm,szymanowicz2026lagernvs}. However, these models remain challenged by unconstrained photo collections, where images of the same scene can differ substantially in illumination, weather, exposure, and camera processing. Transient objects, such as pedestrians, vehicles, and temporary structures, further occlude the underlying scene. A model must therefore synthesize a coherent static scene from incomplete observations while accounting for image-dependent appearance. \par

Recent methods have begun to address these challenges within feed-forward Gaussian splatting. GenWildSplat~\citep{gupta2026generalizable} augments existing NVS training data with synthetic lighting variations and transient objects, and uses segmentation masks to suppress transients. However, its synthetic augmentations capture a narrower range of appearance variations than the large-scale real-world photo collections in our proposed dataset. WildSplatter~\citep{fujimura2026wildsplatter} trains on source-view pairs sampled from MegaScenes~\citep{tung2024megascenes} and restricts supervision to regions with cross-view depth consistency. Its pair-based training does not expose the model to configurations that require combining complementary observations from more than two source views. Our evaluations nonetheless reveal persistent difficulties in suppressing transient artifacts in both methods. 
Furthermore, differences in evaluation datasets and protocols complicate comparisons, motivating a common benchmark with clearly specified protocols. \par

To address these limitations, we introduce the Wild-NVS dataset and benchmark for novel view synthesis from in-the-wild images. Built upon the scene reconstructions provided by MegaDepth-X~\citep{megadepthx}, Wild-NVS captures real variations in appearance and transient occlusion. Our sampling strategy constructs source--target view sets using bidirectional covisibility, joint target coverage, and viewpoint diversity, providing geometrically verified training examples with multiple source views. We establish scene-level training, validation, and test splits, together with explicit source-view selection and evaluation protocols for $\{4, 6, 8, 10, 12\}$ view inputs, providing a common benchmark for assessing feed-forward methods. \par

\begin{figure}[t]
    \centering
    \includegraphics[width=0.9\linewidth]{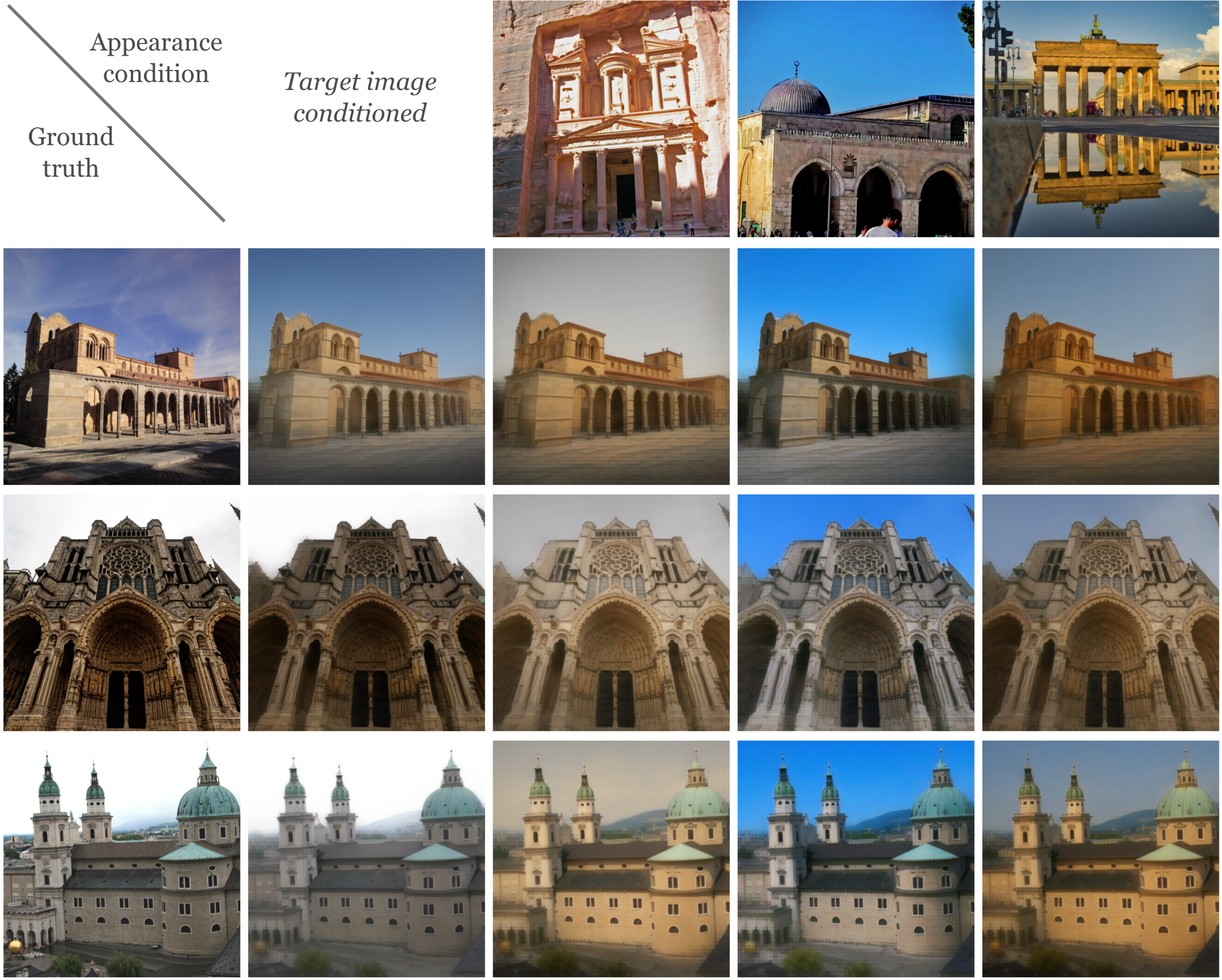}
    \caption{Appearance conditioning to target views using images from a different scene. Each row denotes a single target rendered using different appearance conditioning views (shown in row 1).}
    \label{fig:app-transfer}
    \vspace{-1em}
\end{figure}

We also propose Wild-NVS, a feed-forward model that extends LagerNVS~\citep{szymanowicz2026lagernvs} with appearance conditioning and transient feature suppression. Unlike prior deterministic in-the-wild methods, which predict explicit 3D Gaussians, Wild-NVS encodes the source views into latent tokens and decodes the target view from them. An appearance encoder extracts a compact code from a conditioning image, allowing the decoder to render the desired appearance through a bottleneck designed to limit scene-specific structural information. Decoding from latent tokens allows us to leverage a transient prediction head to identify potentially transient content in the source tokens and guide the decoder to reduce the influence of transients in the synthesized view. Experiments on the Wild-NVS benchmark and PhotoTourism demonstrate the benefits of both dataset adaptation and our complete model. Wild-NVS achieves consistent improvement among the evaluated deterministic feed-forward methods across PSNR, SSIM, and LPIPS on both datasets. Qualitative results further demonstrate appearance transfer from different scenes to synthesize targets (Figure~\ref{fig:app-transfer}) and improved transient artifact mitigation while preserving static scene details. 

\section{Related Work}
\label{sec:related}

\textbf{Novel view synthesis from in-the-wild images:}
Unconstrained photo collections violate the static, photometrically consistent scene assumption of standard NVS, requiring separate treatment of image-dependent appearance and transient occluders. NeRF-W~\citep{nerfw} introduced per-image appearance embeddings together with a transient head with learned uncertainty. Subsequent Gaussian splatting methods follow the same decomposition. WildGaussians~\citep{kulhanek2024wildgaussians} maps per-image and per-Gaussian embeddings to an affine transformation of Gaussian colors and uses uncertainty estimation to down-weight transients. GS-W~\citep{zhang2024gaussian} and Wild-GS~\citep{xu2024wild} extract local appearance from a reference image, via adaptive feature sampling and tri-plane features respectively, and both predict 2D visibility maps to handle transients. All of these methods require per-scene optimization.

\textbf{Feed-forward novel view synthesis:}
Feed-forward models learn reconstruction priors from large multi-view datasets and either predict explicit Gaussians~\citep{jiang2025anysplat,depthanything3} or decode target views directly from latent representations~\citep{jin2024lvsm,szymanowicz2026lagernvs}, but do not model image-dependent appearance or transients. WildCAT3D~\citep{alper2025wildcat3dappearanceawaremultiviewdiffusion} trains a multi-view diffusion model on in-the-wild collections by conditioning on low-dimensional appearance embeddings from a feed-forward encoder, generating novel views from a single input image with controllable global appearance. Among deterministic methods, GenWildSplat~\citep{gupta2026generalizable} and WildSplatter~\citep{fujimura2026wildsplatter} extend feed-forward Gaussian splatting with a compact per-image appearance code that modulates Gaussian colors. GenWildSplat trains on outdoor DL3DV~\citep{ling2024dl3dv} scenes augmented with diffusion-based relighting and pasted COCO object segments, and relies on an external segmentation network 
to exclude transients. WildSplatter trains on MegaScenes~\citep{tung2024megascenes} with two context views per target and restricts the loss to depth-consistent target regions; transients in the context views are not modeled explicitly. In contrast to these Gaussian-based approaches, our method builds on a latent NVS model~\citep{szymanowicz2026lagernvs} that decodes target views directly from source tokens, which allows a learned transient head to suppress transient content at the token level before decoding. We train it on real appearance variation and transient occlusion using geometrically verified multi-view source sets.

\textbf{Evaluation of in-the-wild NVS:}
No common benchmark exists for multi-view feed-forward NVS from in-the-wild images. GenWildSplat evaluates on three PhotoTourism and 20 MegaScenes scenes without identifying the scenes or the source and target images, and WildSplatter evaluates on six NeRF-OSR~\citep{rudnev2022nerf} scenes without listing the selected images. Their results can therefore neither be reproduced nor compared. We establish the first such benchmark, with scene-level splits and fixed source-view selection and evaluation protocols for $\{4, 6, 8, 10, 12\}$ view inputs.

\section{Background}
\label{sec:background}
Our goal is to design a model that takes in a set of unconstrained source images $I_1, \dots, I_V \in \mathbb{R}^{3 \times H \times W}$ of a given 3D scene, the parameters of the target camera $\boldsymbol{c}$, and an appearance conditioning image $\boldsymbol{A}$ to synthesize the novel target view of the 3D scene.
This can be formally written as $I = f(\boldsymbol{c}, \boldsymbol{A} \vert I_1, \boldsymbol{c}_1, \dots , I_V, \boldsymbol{c}_V)$, where the source camera $\boldsymbol{c}_1, \dots , \boldsymbol{c}_V$ parameters are optionally provided. We aim to achieve this novel view synthesis capability with a feed-forward model using latent representations from an encoder with 3D inductive bias, bypassing the need for an explicit 3D scene reconstruction. In the following section we describe LagerNVS~\citep{szymanowicz2026lagernvs}, the method that we extend in Wild-NVS to achieve this goal.

\textbf{LagerNVS:} LagerNVS is a transformer based encoder-decoder architecture, where the source images are encoded independently of the target image into a latent representation $\mathbf{F}$ which is then decoded into the target image by the decoder. The NVS function $f$ can thus be represented as a composition of an encoder $\texttt{Enc}$: $\mathbf{F} = \texttt{Enc}(I_1, \boldsymbol{c}_1, \dots , I_V, \boldsymbol{c}_V),$ and a decoder $\texttt{Dec}$: $I = \texttt{Dec}(\mathbf{F}; \boldsymbol{c})$,
where the encoder is built on top of the VGGT model~\citep{vggt}. While effective in controlled settings, LagerNVS fails under severe photometric variations and transient occlusions typical of in-the-wild photography. We extend this foundation to handle such unconstrained conditions.

\section{Wild-NVS benchmark}
\label{sec:wild-nvs-benchmark}

Training feed-forward novel-view synthesis models on unconstrained imagery requires source views that jointly observe the target while spanning diverse viewpoints. We introduce Wild-NVS, a dataset and benchmark built on MegaDepth-X~\citep{megadepthx} reconstructions. Our view-set construction balances depth-based target coverage with viewpoint diversity, providing a large training corpus alongside fixed validation and test benchmarks on held-out landmarks. \par

\subsection{Source--target view-set construction}
Our MegaDepth-X corpus contains 1,868 reconstructions of 1,633 landmarks and approximately 440,000 images. Within each reconstruction, we construct \emph{view sets}, each consisting of a target image and an ordered list of up to 64 source images. We first identify sources that observe parts of the target, then select and order them to balance joint target coverage with viewpoint diversity. \par

\textbf{Covisibility.} We measure how much of a target view $i$ is also observed in a source view $j$ using a depth-warping test~\citep{fujimura2026wildsplatter}. For each pixel $p\in\mathcal{V}_i$---where $\mathcal{V}_i$ denotes the target pixels with valid MVS depth---we backproject it to 3D and project it into source view $j$, obtaining an image location $q_p$ and a depth $z_j(p)$ in the source camera frame. The source is considered to observe this point if $z_j(p)$ agrees with the source MVS depth map $D_j$ at $q_p$, within a log-depth tolerance $\tau$. The covisibility score $C_{ij}$ is the fraction of the target's valid-depth pixels that pass this test:
\begin{equation}
C_{ij} \;=\; \frac{1}{|\mathcal{V}_i|}\sum_{p\in\mathcal{V}_i} \mathbf{1}\Big[\,\big|\log z_j(p) - \log D_j(q_p)\big| \le \tau\,\Big].
\label{eq:covis}
\end{equation}
The indicator is zero if the projection lies outside the source image or behind the source camera, or if the source depth is invalid. \emph{Joint target coverage} counts each valid-depth target pixel that passes the test in at least one source. Both scores are normalized by the number of valid-depth target pixels.

\textbf{Candidate filtering.} A source $j$ is a candidate for target $i$ if $C_{ij}\ge0.20$ and $C_{ji}\ge0.15$; the reverse score helps reject severe scale mismatches. We also suppress near-duplicate views using camera baseline, viewing direction, and relative focal length. A target is retained for source selection if it has sufficient valid-depth pixels and at least three candidates after this filtering. At most 64 candidates are kept, ranked by forward covisibility.

\textbf{Source ordering.} We initialize the source list with a seed pair selected for its joint target coverage and viewpoint spread. Spread measures separation in camera position and viewing direction. We then add sources that extend coverage while favoring viewpoints separated from those already selected. Among candidates that add a minimum amount of new coverage, we choose the one with the greatest spread. If no candidate meets this, we choose the candidate that adds the most coverage.

Once joint coverage reaches 80\%, we select by viewpoint spread alone until the list contains eight sources or the candidates are exhausted. Any remaining candidates are appended using a score that combines additional coverage and viewpoint spread. We accept a view set if its first up to eight sources jointly cover at least 80\% of the target's valid-depth pixels and meet a minimum separation criterion between source views. The resulting dataset contains 170,559 view sets across 1,805 reconstructions. Exact objectives, thresholds, and seed-selection fallbacks are given in Appendix~\ref{app:dataset}.

\textbf{Training source sampling.} The stored list supports training with different source counts and combinations. We use 2--8 sources per training sample.
When drawing a subset, we first choose one of the stored seed pairs at random; each pair covers at least 55\% of the target's valid-depth pixels. We fill the remaining slots by weighted sampling from the rest, favoring sources that contributed coverage or viewpoint spread during construction. Finally, we shuffle the selected sources.

\subsection{Splits and benchmark}
We split the corpus by landmark, keeping all reconstructions of each landmark in the same split. Training, validation, and test contain 1,500, 58, and 75 landmarks, respectively, with $\sim$150K, $\sim$8K, and $\sim$8K view sets. These are the full view-set pools; the fixed validation and test benchmarks use subsets selected from the held-out pools. The PhotoTourism~\citep{phototourism} evaluation landmarks and their immediate surroundings are manually assigned to the test split to keep them out of training. \par

To construct the benchmark, we group views by reconstruction community, obtained by Louvain community detection~\citep{blondel2008fast} on the graph of views sharing reconstructed 3D points. Retaining every view set with at least twelve sources and sampling up to three per community gives 1048 test cases each with a distinct target. Each case is evaluated at every source count $n\in\{4,6,8,10,12\}$ by serving its first $n$ sources, so the target is fixed and the source sets are nested. 
We randomize presentation order while fixing one anchor source across counts.

\section{Feed-forward Wild-NVS}
\label{sec:method}
\begin{figure}[t]
    \centering
    \includegraphics[width=\linewidth]{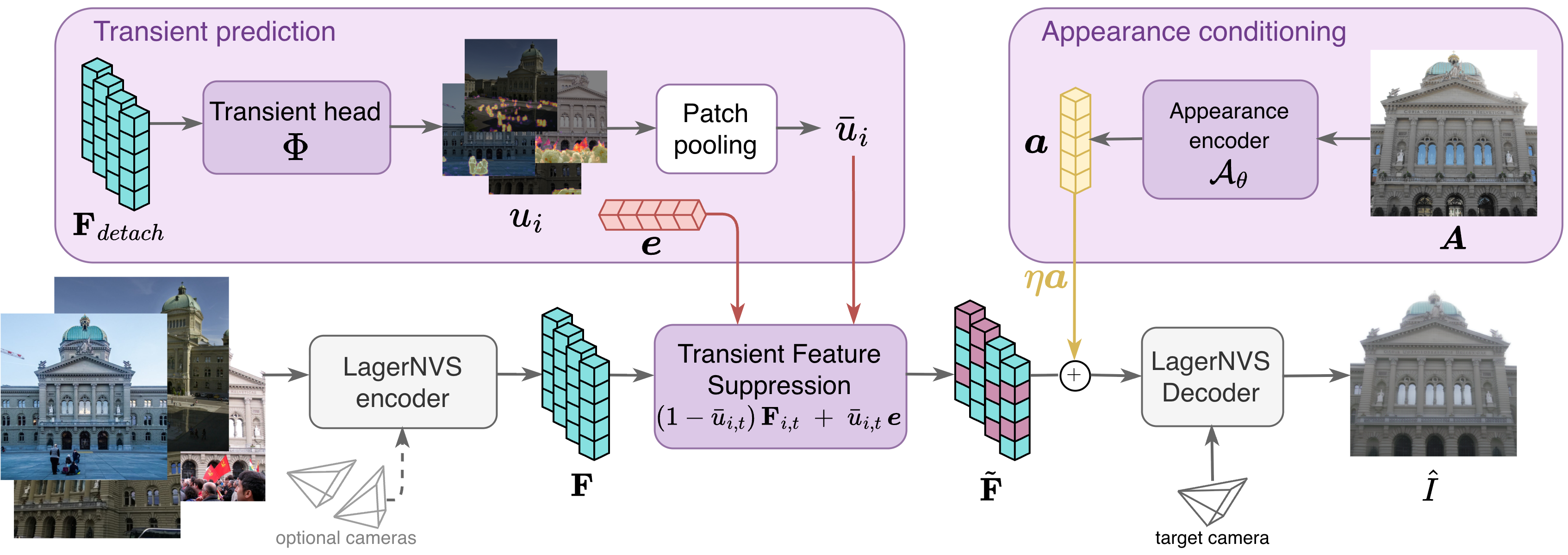}
    \caption{\textbf{Wild-NVS pipeline}. We adapt LagerNVS to model varying appearances in unconstrained images using the appearance encoder $\mathcal{A}_{\theta}$, and predict transients using the transient head $\Phi$. A learnable transient embedding $\boldsymbol{e}$ facilitates transient feature suppression in the encoder features $\mathbf{F}$. The transient suppressed features are conditioned with appearance code $\boldsymbol{a}$ and passed to the decoder.}
    \label{fig:main-fig}
    \vspace{-1em}
\end{figure}

We present Wild-NVS, a feed-forward novel view synthesis model that extends LagerNVS~\citep{szymanowicz2026lagernvs} with appearance conditioning and transient feature suppression for in-the-wild photo collections. Figure~\ref{fig:main-fig} provides an overview of the architecture. \par

Wild-NVS consists of four primary modules. The LagerNVS encoder $\texttt{Enc}$ processes the source images $\{I_1, \dots , I_V \}$ to extract latent features $\mathbf{F} = \{\mathbf{F}_1, \dots , \mathbf{F}_V \}$. An appearance encoder $\mathcal{A}_{\theta}$ generates the global appearance embedding $\boldsymbol{a}$ which enables the decoder to model image-dependent illumination changes (Section~\ref{sec:appearance modeling}). A transient prediction head $\Phi$ predicts a transient probability map for each source view $i$ from its latent features $\mathbf{F}_i$ which guide feature suppression before decoding (Section~\ref{sec:transient}). Finally, the decoder $\texttt{Dec}$ synthesizes the target view using the transient-suppressed, appearance-conditioned features and the target camera parameters. 


\subsection{Appearance modeling}
\label{sec:appearance modeling}
Existing methods such as WildGaussians~\citep{kulhanek2024wildgaussians} and NeRF-W~\citep{nerfw} model appearance by learning a per-image appearance embedding. In the per-scene optimization domain this is feasible, since a new embedding for the target view can be optimized at test time prior to inference. We instead train a bottlenecked appearance encoder to predict an appearance code from a conditioning image $\boldsymbol{A}$, similar to recent feed-forward approaches~\citep{alper2025wildcat3dappearanceawaremultiviewdiffusion}.\par

Our appearance encoder $\mathcal{A}_\theta$ is a lightweight convolutional neural network (CNN) that acts as an information bottleneck. The convolutional features are globally average-pooled into an 8-dimensional code, which a two-layer MLP expands to the final appearance embedding $\boldsymbol{a}\in\mathbb{R}^{d}$, matching the decoder embedding dimension $d$. The appearance condition is directly injected into the source features, preserving the internal decoder architecture. The embedding $\boldsymbol{a}$ is broadcast across all source views and added to every source token $\mathbf{F}_i$ via a learned scalar gate $\eta$:
\begin{equation}
    \hat{\mathbf{F}}_i \;=\; \mathbf{F}_i + \eta\,\boldsymbol{a}, \qquad i = 1,\dots,V.
    \label{eq:app-inject}
\end{equation}
By substituting $\hat{\mathbf{F}}$ for $\mathbf{F}$ in all subsequent operations, appearance information naturally propagates to the target tokens through the decoder layers. 
We initialize $\eta$ to zero to prevent representational drift at the beginning, allowing the model to progressively learn the optimal injection strength. 

\subsection{Transient modeling}
\label{sec:transient}
To model the transient components, we train a transient prediction head $\Phi$ to output a per-pixel transient probability $u_i(p)\in[0,1]$ for each source view. We leverage the multiview-aggregated features $\mathbf{F}_i$ from the encoder, corresponding to view $i$ to predict the transient probability map:
\begin{equation}
u_i \;=\; \Phi\big(\mathrm{sg}[\mathbf{F}_i]\big) \in [0,1]^{h\times w},
\label{eq:head}
\end{equation}
where $\mathrm{sg}[\cdot]$ is the stop-gradient operator, and $h\times w$ is the label resolution. \par

\textbf{Transient labels:} To supervise the transient prediction head, we leverage an instance segmentation network~\citep{jocher2023ultralytics} followed by a post-processing step that filters out false positives on static objects using the SfM reconstruction and MVS depth available in the Wild-NVS dataset. Every pixel of every image is assigned one of three labels: \emph{transient}, \emph{ignore}, or \emph{static}. \par

We run the pre-trained segmentation network on every image and extract instances of the movable classes from the COCO class list as transient candidates. For a candidate $m$ with instance mask $\mathcal{M}_m$, we measure its persistence in the scene using two statistics: the density $\rho_m$ of observed SfM keypoints, relative to the density over the whole image; and the median track length $\ell_m$ of those points, compared with the scene-wide median $\bar\ell$. A transient candidate is deemed persistent if:
\begin{equation}
|\mathcal{M}_m| \ge A_{\min}
\quad\text{and}\quad
\big(\rho_m \ge \rho_{\min} \;\;\text{or}\;\; \ell_m - \bar\ell \ge \Delta\ell\big),
\label{eq:persistent}
\end{equation}
labeling the pixels \emph{ignore}. This effectively filters out false positive detections on persistent objects like statues or parked vehicles. The remaining candidate pixels are labeled as \emph{transient} ($\mathcal{M}_{\mathrm{trans}}$). \par

Static labels are derived from a combination of geometric and semantic evidence. Let $\mathcal{P}$ denote the pixels of observed SfM points with a triangulated 3D point, dilated by a small radius; $\mathcal{V}$ the pixels with valid MVS depth; $\mathcal{S}$ the pixels classified as sky by the sky head of Depth Anything~3~\citep{depthanything3}; and $\mathcal{T}$ the union of all movable class instances. The mask of statically labeled pixels is then defined as
$\mathcal{M}_{\mathrm{static}} \;=\; \big(\mathcal{P}\cup\mathcal{V}\cup\mathcal{S}\big)\setminus\mathcal{T}$. We provide further details in Appendix~\ref{app:labels}.

We train the transient head with binary cross-entropy
averaged over pixels in
$\mathcal{M}_{\mathrm{trans}}\cup\mathcal{M}_{\mathrm{static}}$, with labels 1 and 0, respectively. Ignored pixels do not contribute to the loss.

\textbf{Transient feature suppression:} To prevent transient objects in the source images from corrupting the target view, we leverage the predicted transient maps $u_i$ to suppress dynamic objects in the source features before they reach the decoder. We introduce a learnable transient token $\boldsymbol{e}\in\mathbb{R}^{d}$ and interpolate it with the original source tokens based on the transient probability:
\begin{equation}
\tilde{\mathbf{F}}_{i,t} \;=\; (1-\bar{u}_{i,t})\,\mathbf{F}_{i,t} \;+\; \bar{u}_{i,t}\,\boldsymbol{e},
\label{eq:modulation}
\end{equation}
where $\bar{u}_{i,t}$ is the patch-level transient probability for token $t$, obtained by pooling the high-resolution transient map $u_i$. The appearance embedding from Eq.~\ref{eq:app-inject} is subsequently added to these suppressed tokens $\tilde{\mathbf{F}}_i$. Although the transient token $\boldsymbol{e}$ receives no explicit supervision, interpolating it directly via the supervised transient probabilities forces the model to implicitly learn a canonical representation for transient features, effectively mitigating dynamic occluders. \par

\subsection{Model Training}
\label{sec:training}
Wild-NVS is trained using a photometric loss that combines a pixel-wise L2 loss and a perceptual loss, following LagerNVS~\citep{szymanowicz2026lagernvs}. To prevent the model from penalizing itself for failing to reconstruct unpredictable transient objects, the photometric loss is applied exclusively to the static content pixels in the target view using a binary supervision mask $\mathcal{K}$:
\begin{equation}
\mathcal{L}_{\mathrm{photo}} \;=\; \frac{1}{|\mathcal{K}|}\sum_{p\in\mathcal{K}} \big\lVert \hat{I}(p) - I(p) \big\rVert_2^2 \;+\; \lambda_{\mathrm{p}}\, \mathcal{L}_{\mathrm{perc}}\big(\hat{I}\odot\mathcal{K},\, I\odot\mathcal{K}\big).
\label{eq:photo}
\end{equation}
The mask $\mathcal{K}$ is obtained by binarizing the predicted transient map of the target view using a threshold $\delta$. Crucially, to prevent data leakage, these target-side transient probabilities are predicted via a separate forward pass where the target view is appended to the source view list without gradients. This ensures that the source tokens used for rendering never attend to the target image. \par

\textbf{Training schedule:} The network components are introduced in three distinct phases within a single continuous training run. In the first phase, the VGGT decoder, and the appearance encoder are trained on the unmasked photometric loss alongside low-rank (LoRA) finetuning of the VGGT encoder. In the second phase, the transient prediction head is enabled and trained on features detached from the encoder. In the third and final phase, the feature suppression and target-side masking are activated, and all components are optimized jointly. \par

\section{Experiments}
Here we provide a detailed evaluation of our method Wild-NVS towards novel view synthesis from in-the-wild images. We present the datasets used for training, and evaluation, our baselines for comparisons, and specify implementation details of our method. \par

\textbf{Datasets:} Our method is trained using the train set of the proposed Wild-NVS dataset, consisting of 1500 landmarks from MegaDepth-X. This dataset provides real-world in-the-wild image collections that span varied camera settings, diverse transient occluders, and changing illumination. We evaluate our method on two datasets, the proposed Wild-NVS dataset, and the PhotoTourism dataset. We evaluate on the \textit{Brandenburg Gate}, \textit{Sacre Coeur} and the \textit{Trevi Fountain scenes} for the PhotoTourism dataset using six source views as in GenWildSplat. We follow the steps detailed in Section~\ref{sec:wild-nvs-benchmark} to choose the source views across comparisons of all methods. \par

\textbf{Baselines:}
We compare against LagerNVS~\citep{szymanowicz2026lagernvs}, a latent representation based feed-forward novel view synthesis method. We evaluate both its original pretrained model, denoted as \textit{LagerNVS}, and a version finetuned on our Wild-NVS dataset, denoted as \textit{LagerNVS-FT}. This comparison assesses the benefit of adapting the baseline to the proposed dataset. We additionally compare against GenWildSplat~\citep{gupta2026generalizable} and WildSplatter~\citep{fujimura2026wildsplatter}, two feed-forward methods that explicitly reconstruct scenes using Gaussian splatting~\citep{kerbl20233d}. \par

\textbf{Implementation Details:} We implement Wild-NVS in PyTorch, building on LagerNVS. We apply LoRA finetuning to the VGGT-based encoder and finetune the camera encoding MLP and the decoder, which consists of 12 transformer blocks~\citep{vaswani2017attention}. Training proceeds in three stages over 125K steps. During the first 45K steps, we jointly optimize these components and the appearance encoder using the unmasked photometric loss. From step 45K onwards, we additionally train the transient prediction head on detached encoder features. At step 60K, we activate transient feature suppression and photometric masking, continuing training until step 125K. \par

\subsection{Results}
\begin{table}[tb]
    \centering\small
    \caption{Quantitative results on the Wild-NVS dataset across four, six and eight source view inputs.}
    \vspace{-0.5em}
    \resizebox{\columnwidth}{!}{%
    \begin{tabular}{l | ccc | ccc | ccc}
        \toprule
        \multirow{2}{*}{Method} 
        & \multicolumn{3}{c|}{4 Views} 
        & \multicolumn{3}{c|}{6 Views} & \multicolumn{3}{c}{8 Views} \\
        \cmidrule(lr){2-4} \cmidrule(lr){5-7} \cmidrule(lr){8-10}
        & PSNR $\uparrow$ & SSIM $\uparrow$ & LPIPS $\downarrow$ 
        & PSNR $\uparrow$ & SSIM $\uparrow$ & LPIPS $\downarrow$ 
        & PSNR $\uparrow$ & SSIM $\uparrow$ & LPIPS $\downarrow$ \\
        \midrule
        LagerNVS (CVPR$^\prime$26)  & 12.99 & 0.448 & 0.654 & 13.18 & 0.451 & 0.641 & 13.31 & 0.452 & 0.633 \\
        LagerNVS-FT & 14.64 & 0.488 & 0.520 & 14.88 & 0.497 & 0.500 & 15.04 & 0.503 & 0.488 \\
        GenWildSplat (CVPR$^\prime$26) & 12.59 & 0.377 & 0.630 & 13.14 & 0.387 & 0.621 & 13.51 & 0.396 & 0.616 \\
        WildSplatter & 12.95 & 0.366 & 0.607 & 13.29 & 0.381 & 0.600 & 13.48 & 0.390 & 0.597 \\
        \rowcolor{blue!20} Wild-NVS  & \textbf{17.37} & \textbf{0.523} & \textbf{0.463} & \textbf{17.65} & \textbf{0.532} & \textbf{0.445} & \textbf{17.81} & \textbf{0.537} & \textbf{0.434} \\
        \bottomrule
    \end{tabular}
    }
    \vspace{-1em}
    \label{table:wild-nvs_results}
\end{table}

\begin{table}[b]
    \centering\small
    \caption{Quantitative results on the PhotoTourism dataset.}
    \vspace{-0.5em}
    \resizebox{\columnwidth}{!}{%
    \begin{tabular}{l | ccc | ccc | ccc}
        \toprule
        \multirow{2}{*}{Method} 
        & \multicolumn{3}{c|}{Brandenburg Gate} 
        & \multicolumn{3}{c|}{Sacre Coeur} & \multicolumn{3}{c}{Trevi Fountain}\\
        & PSNR $\uparrow$ & SSIM $\uparrow$ & LPIPS $\downarrow$ 
        & PSNR $\uparrow$ & SSIM $\uparrow$ & LPIPS $\downarrow$ & PSNR $\uparrow$ & SSIM $\uparrow$ & LPIPS $\downarrow$ \\
        \midrule
        LagerNVS (CVPR$^\prime$26)    & 12.29 & 0.599 & 0.575 & 13.24 & 0.476 & 0.545 & 13.23 & 0.341 & 0.626\\
        LagerNVS-FT & 16.39 & 0.702 & 0.389 & 15.50 & 0.615 & 0.350 & 16.81 & 0.527 & 0.379 \\
        GenWildSplat (CVPR$^\prime$26) & 14.56 & 0.566 & 0.550 & 15.71 & 0.497 & 0.497 & 15.70 & 0.376 & 0.521\\
        WildSplatter & 12.64 & 0.529 & 0.522 & 15.87 & 0.487 & 0.425 & 16.94 & 0.388 & 0.407\\
        \rowcolor{blue!20} Wild-NVS & \textbf{21.55} & \textbf{0.743} & \textbf{0.310} & \textbf{19.65} & \textbf{0.644} & \textbf{0.307} & \textbf{19.53} & \textbf{0.541} & \textbf{0.360}\\
        \bottomrule
    \end{tabular}
    }
    \label{table:phototourism_results}
\end{table}


\textbf{Evaluation protocol:} We report PSNR, SSIM, and LPIPS~\citep{zhang2018unreasonable} after center-cropping target images to squares and resizing them to each method's native rendering resolution: $448\times448$ for GenWildSplat, $504\times504$ for WildSplatter, and $512\times512$ for Wild-NVS and LagerNVS, so that all methods are scored on the same image region. Wild-NVS and both Gaussian-splatting baselines extract their appearance embedding from the held-out target image, whereas LagerNVS and LagerNVS-FT have no appearance input. Each baseline follows its published inference protocol for cameras. GenWildSplat does not accept camera parameters; following its original evaluation setup~\citep{gupta2026generalizable}, it predicts the target camera with VGGT jointly with the source views and uses YOLO masks for source-image transient suppression. WildSplatter predicts source cameras with Depth-Anything-3 and renders from the COLMAP target pose, aligned and rescaled to its predicted frame. Wild-NVS uses the COLMAP source and target cameras.

\textbf{Quantitative evaluations:} Table~\ref{table:wild-nvs_results} reports results with 4-, 6-, and 8-views, with additional results in Appendix~\ref{app:view-count-results}. Finetuning LagerNVS on our dataset improves PSNR by 1.65/1.70/1.73~dB, respectively, surpassing GenWildSplat and WildSplatter across all metrics. Wild-NVS achieves further PSNR gains of 2.73/2.77/2.77~dB over LagerNVS-FT, alongside improvements in SSIM and LPIPS, demonstrating the benefits of our combined appearance and transient modeling. With more views, Gaussian splatting based methods surpass LagerNVS, with GenWildSplat surpassing WildSplatter at 8 views. We hypothesize this is due to the two-view training regime of WildSplatter. Wild-NVS achieves the best results; even with four views, it outperforms every baseline using more views. \par

Table~\ref{table:phototourism_results} shows that Wild-NVS also achieves the best PSNR, SSIM, and LPIPS across all three PhotoTourism scenes. It improves PSNR over the strongest baseline for each scene by 5.16~dB on Brandenburg Gate (against LagerNVS-FT), 3.78~dB on Sacre Coeur, and 2.59~dB on Trevi Fountain (against WildSplatter), demonstrating that its gains extend beyond the Wild-NVS benchmark. \par
\begin{figure}[t]
    \centering
    \includegraphics[width=0.92\linewidth]{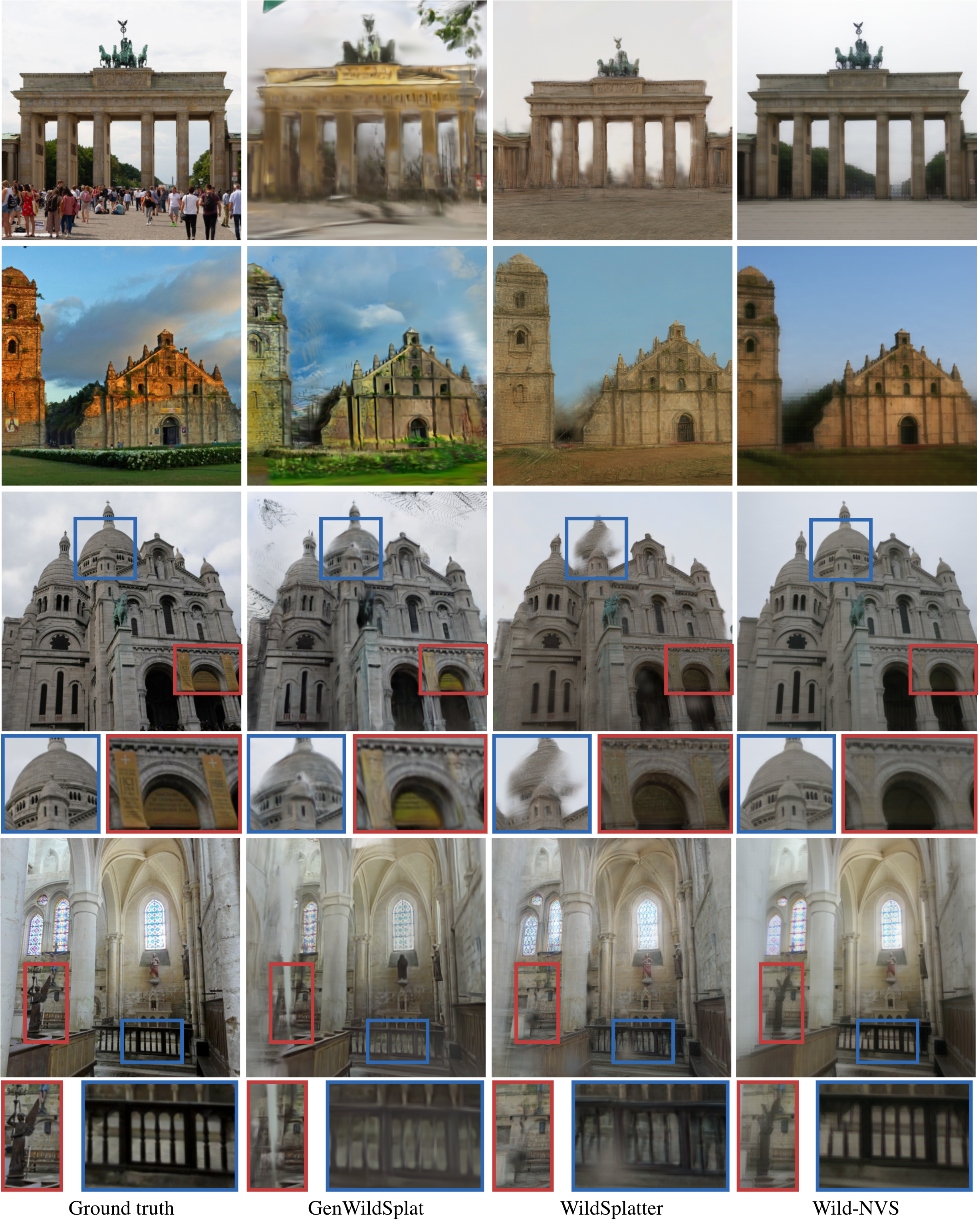}
    \vspace{-0.5em}
    \caption{Qualitative results on the Wild-NVS dataset. Wild-NVS renders views preserving geometric structure with fine edges (row 1, row 3 dome, row 4 railing), models varying appearances (row 2), and removes transient objects (row 3 banners) while preserving static objects (row 4 sculpture).
    }
    \label{fig:qualitative-results}
    \vspace{-1.5em}
\end{figure}

\begin{figure}[t]
    \centering
    \includegraphics[width=\linewidth]{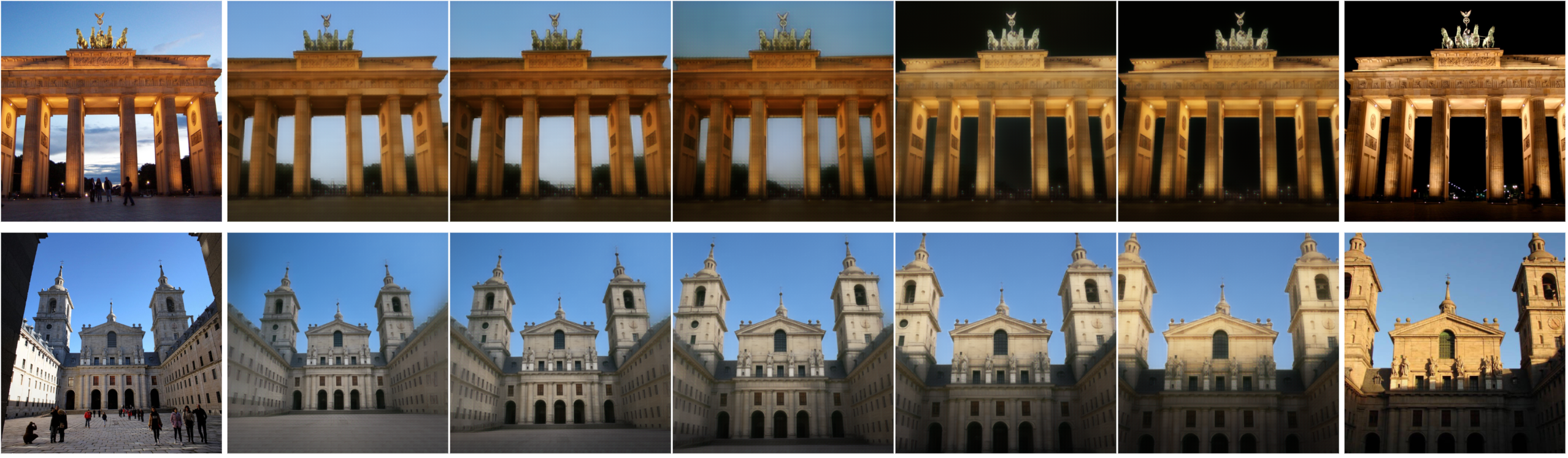}
    \caption{Interpolations of the appearance embedding $\boldsymbol{a}$ of two target images (far left, far right) used to render the target image at the interpolated camera pose using Wild-NVS. 
    }
    \label{fig:app-interpolation}
    \vspace{-1.5em}
\end{figure}


\textbf{Qualitative evaluations:} Figure~\ref{fig:qualitative-results} compares Wild-NVS with existing methods for novel view synthesis from in-the-wild images. The first row illustrates the difficulty of reconstructing scenes with dense transient occlusions. In GenWildSplat, regions corresponding to YOLO-masked tourists bleed into the rendered view as dark blobs. WildSplatter produces thin, elongated artifacts across the courtyard and residual blobs near the base of the Brandenburg Gate. Although Wild-NVS does not fully recover the courtyard details, it reduces these artifacts and better preserves the sharp boundaries of the gate's columns. The blue boxes in the third and fourth scene examples further highlight its preservation of fine architectural structure, including the dome details and the railing. \par

The red box in the third scene example highlights differences in transient suppression. Wild-NVS removes the banners while retaining the grooves around the arch. WildSplatter partially suppresses the banners but also loses these architectural details, while GenWildSplat retains visible banner content and introduces surrounding distortions. In the final example, both baselines largely omit the sculpture highlighted in red, whereas Wild-NVS partially reconstructs its form. These examples illustrate the importance of suppressing transient content while retaining static objects and structural details. Additional results, together with their source views, are provided in the appendix. \par

Wild-NVS also better captures the warm appearance of the target in the second row of Figure~\ref{fig:qualitative-results}, although it does not reproduce the detailed cloud structure or localized illumination exactly. Like prior methods, Wild-NVS uses an appearance conditioning image to control the rendered appearance. During training, the target image supplies this conditioning through a compact latent code, with a strong bottleneck designed to limit structural information leakage. Figure~\ref{fig:app-transfer} demonstrates appearance transfer using conditioning images from multiple scenes. The renderings exhibit changes in color tone, brightness, and sky appearance while retaining the structure of the source scene. This provides qualitative evidence that the conditioning code can transfer appearance without requiring the conditioning image to depict the same scene. Finally, Figure~\ref{fig:app-interpolation} shows renderings obtained by jointly interpolating camera poses and appearance codes between two views of the same scene. The sequences transition between the endpoint appearances, including dusk-to-night conditions, while maintaining recognizable architectural structure and suppressing foreground pedestrians. \par

\subsection{Ablations}

\begin{minipage}[t]{0.53\textwidth}
    \textbf{Transient mitigation:} Table~\ref{table:ablation_results} shows that appearance conditioning accounts for most of the quantitative gains, improving PSNR by 2.50~dB over LagerNVS-FT. Transient suppression further improves LPIPS and PSNR a little but slightly reduces SSIM, despite visibly mitigating transient artifacts (Figure~\ref{fig:transient-ablation}). We hypothesize that reference-based metrics understate this benefit because target photographs themselves contain transients. Removing transients from commonly occurring places can reduce agreement with the reference. To assess transient artifacts directly, we compare paired renderings from rows 1 and 2
    on 1{,}626 test pairs using GPT-6 Astra as a judge, and validate its labels with a
    human study on a stratified subset of 120 pairs (244 judgments), reweighted to the full
    set. Human raters find ghost-like transient artifacts in 18.0\% of appearance-
\end{minipage}%
\hfill
\begin{minipage}[t]{0.46\textwidth}
    \centering
    \vspace{-0.5em}

\captionof{table}{Component ablation at 100K steps.}
\label{table:ablation_results}
\vspace{-0.5em}
\resizebox{\linewidth}{!}{%
\begin{tabular}{l l | ccc}
    \toprule
    Row & Method & PSNR $\uparrow$ & SSIM $\uparrow$ & LPIPS $\downarrow$ \\
    \midrule
    0 & LagerNVS-FT             & 14.98 & 0.503 & 0.488 \\
    1 & + Appearance encoder    & 17.48 & 0.527 & 0.458 \\
    2 & + Transient suppression & 17.49 & 0.518 & 0.450 \\
    \bottomrule
\end{tabular}%
}
    
    
    \includegraphics[width=0.9\linewidth]{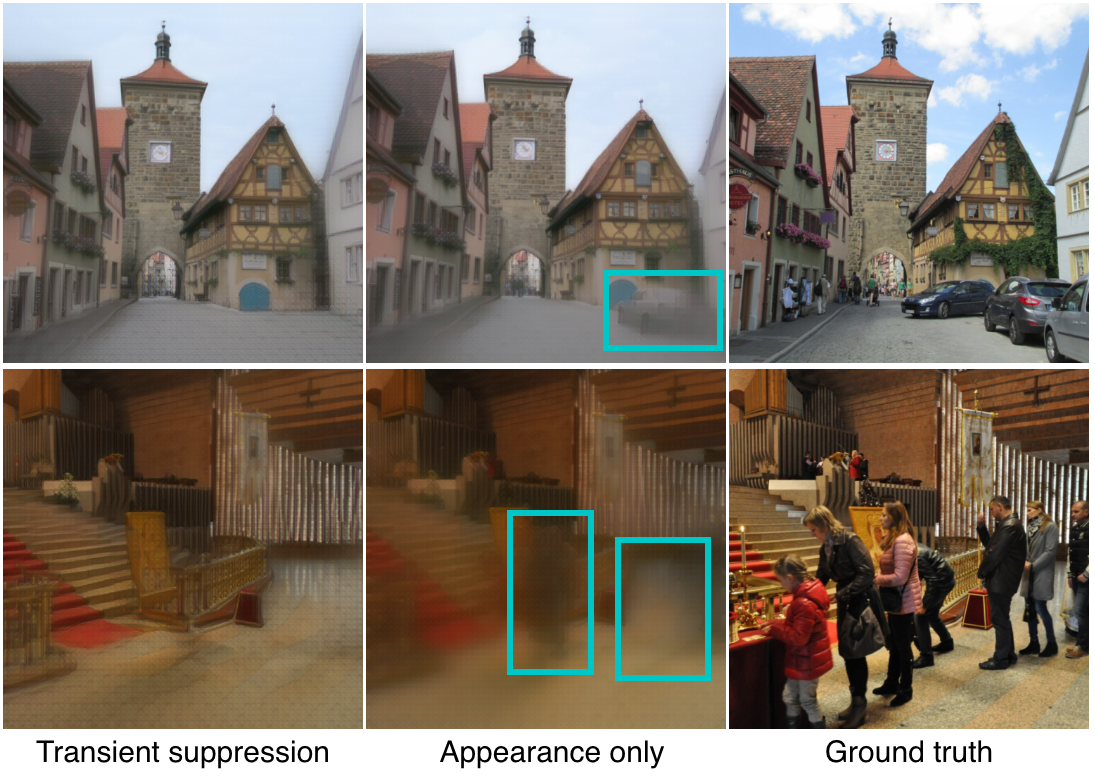}
    \vspace{-0.8em}
    \captionof{figure}{Transient mitigation examples.}
    \label{fig:transient-ablation}
\end{minipage}
only renderings versus 7.7\% for the full model. GPT-6 Astra shows the same trend but flags fewer artifacts overall (10.2\% vs.\ 1.6\%). Details are in
Appendix~\ref{app:transient-results}.
In a separate blind preference study on 60 transient-heavy targets, evaluators chose the
full model as the best transient-free rendering in 91.3\% of judgments. \par

Determining where a transient object from a source view projects into a novel target view is an ill-posed problem. Instead, we designate one of the source views containing transients as the ``target'' view for evaluation. Because the transient regions in this target view are known, we can compute metrics separately over the transient and non-transient regions. To prevent the model from trivially copying the target view, which is also provided as an input, we omit the source camera poses. Table~\ref{table:abl-sourcev-transient} reports results across 50 test samples for the appearance-only model (Wild-NVS-A) and the full model (Wild-NVS), both trained for 100K steps. Wild-NVS-A achieves comparable performance across both regions because it reconstructs the transient objects. In contrast, adding the transient suppression module in Wild-NVS causes metrics in the transient regions to degrade significantly ---confirming that the transients are suppressed rather than copied--- while maintaining performance comparable to Wild-NVS-A in the non-transient regions. Additional details and results are provided in Appendix~\ref{supp:transient-suppression}.

\begin{table}[t]
\centering
\caption{Transient suppression ablation on source view renders.}
\vspace{-0.5em}
\label{table:abl-sourcev-transient}
\resizebox{0.95\linewidth}{!}{
\begin{tabular}{llcccccc}
\toprule
& & \multicolumn{3}{c}{Non-transient} & \multicolumn{3}{c}{Transient} \\
\cmidrule(lr){3-5}\cmidrule(lr){6-8}
Appearance input & Method & PSNR$\uparrow$ & SSIM$\uparrow$ & LPIPS$\downarrow$ & PSNR$\downarrow$ & SSIM$\downarrow$ & LPIPS$\uparrow$ \\
\midrule
Target view       & Wild-NVS-A & 29.02 & 0.859 & 0.120 & 27.59 & 0.848 & 0.130 \\
Target view       & Wild-NVS   & 28.23 & 0.856 & 0.126 & 14.18 & 0.303 & 0.598 \\
\bottomrule
\end{tabular}}
\vspace{-1em}

\end{table}

\textbf{Camera information:} Wild-NVS is given COLMAP cameras for all source views, whereas
GenWildSplat takes no cameras as input and WildSplatter estimates source cameras
itself. To isolate this effect, we evaluate Wild-NVS without source cameras under each
baseline's target-camera setting: a VGGT-predicted target
camera similar to GenWildSplat protocol, and a COLMAP target camera as used for WildSplatter. We report the results in Table~\ref{tab:pose_free}. Given the same camera information, Wild-NVS outperforms both baselines by
1.9--2.0\,dB PSNR, with lower LPIPS than GenWildSplat and comparable LPIPS to
WildSplatter. Adding COLMAP source cameras improves Wild-NVS by a further 2.39\,dB.
Wild-NVS can render without source cameras because source-camera conditioning is
withheld with probability 0.2 during training.

\begin{table}[htb]
    \centering\small
    \caption{Effect of camera information on the Wild-NVS dataset.}
    \vspace{-0.5em}
    \label{tab:pose_free}
    \resizebox{0.85\columnwidth}{!}{%
    \begin{tabular}{l l c c c c}
        \toprule
        Method & Target camera & Source cameras & PSNR $\uparrow$ & SSIM $\uparrow$ & LPIPS $\downarrow$ \\
        \midrule
        GenWildSplat & VGGT-predicted & \xmark & 13.35 & 0.394 & 0.619 \\
        Wild-NVS     & VGGT-predicted & \xmark & \textbf{15.28} & \textbf{0.470} & \textbf{0.604} \\
        \midrule
        WildSplatter & COLMAP (rescaled) & \xmark & 13.37 & 0.385 & \textbf{0.599} \\
        Wild-NVS     & COLMAP & \xmark & \textbf{15.36} & \textbf{0.472} & 0.601 \\
        \midrule
        Wild-NVS     & COLMAP & COLMAP & 17.75 & 0.535 & 0.438 \\
        \bottomrule
    \end{tabular}
    }
    \vspace{-1em}

\end{table}

\section{Conclusion}
We presented Wild-NVS, a feed-forward NVS model from latent representations, for in-the-wild images built on LagerNVS. A bottlenecked appearance encoder conditions the decoder on a compact code, and predicted transient probabilities modulate the source tokens before decoding to suppress transient artifacts. We also introduced the Wild-NVS dataset and benchmark, with geometrically verified source--target sets and fixed evaluation protocols. Evaluations on our benchmark and PhotoTourism demonstrate qualitative and quantitative improvements compared to previous methods. \par

\textbf{Limitations.} As a deterministic model, Wild-NVS produces blurry renderings in regions unobserved in the source views, and the global appearance code cannot represent spatially varying lighting. Incorporating generative priors and spatially varying appearance codes are potential solutions.

\subsection*{Acknowledgments}
We thank Lily Goli and Sudarshan Rajagopalan for the insightful feedback and fruitful discussions during this work. \par

This work is supported by the Intelligence Advanced Research Projects Activity (IARPA) via Department of Interior/ Interior Business Center (DOI/IBC) contract number 140D0423C0076. The U.S. Government is authorized to reproduce and distribute reprints for Governmental purposes notwithstanding any copyright annotation thereon. Disclaimer: The views and conclusions contained herein are those of the authors and should not be interpreted as necessarily representing the official policies or endorsements, either expressed or implied, of IARPA, DOI/IBC, or the U.S. Government. \par

\subsection*{AI use statement}
We used generative AI tools to assist with experimental design, methodology feedback, software implementation, dataset reformatting, figure generation, qualitative analysis support, and improving the readability of the manuscript. Generative AI was not used to clean datasets, formulate or refine hypotheses, or interpret results (and tasks such as synthetic dataset generation, theoretical modeling, mathematical proofs, and translation were not part of this work). All AI-assisted code was independently reviewed and tested, and the authors carefully proofread the manuscript and take full responsibility for its final content.

\bibliography{iclr2027_conference}

@inproceedings{rudnev2022nerf,
  title={Nerf for outdoor scene relighting},
  author={Rudnev, Viktor and Elgharib, Mohamed and Smith, William and Liu, Lingjie and Golyanik, Vladislav and Theobalt, Christian},
  booktitle={European Conference on Computer Vision},
  pages={615--631},
  year={2022},
  organization={Springer}
}

@article{megadepthx,
  title   = {Long-tail Internet Photo Reconstruction},
  author  = {Li, Yuan and Xiangli, Yuanbo and Averbuch-Elor, Hadar and Snavely, Noah and Cai, Ruojin},
  journal = {arXiv preprint arXiv:2604.22714},
  year    = {2026}
}

@inproceedings{tung2024megascenes,
  title={Megascenes: Scene-level view synthesis at scale},
  author={Tung, Joseph and Chou, Gene and Cai, Ruojin and Yang, Guandao and Zhang, Kai and Wetzstein, Gordon and Hariharan, Bharath and Snavely, Noah},
  booktitle={European conference on computer vision},
  pages={197--214},
  year={2024},
  organization={Springer}
}

@article{gupta2026generalizable,
  title={Generalizable Sparse-View 3D Reconstruction from Unconstrained Images},
  author={Gupta, Vinayak and Lin, Chih-Hao and Wang, Shenlong and Bhattad, Anand and Huang, Jia-Bin},
  journal={arXiv preprint arXiv:2604.28193},
  year={2026}
}

@article{fujimura2026wildsplatter,
  title={WildSplatter: Feed-forward 3D Gaussian Splatting with Appearance Control from Unconstrained Images},
  author={Fujimura, Yuki and Kushida, Takahiro and Kitano, Kazuya and Funatomi, Takuya and Mukaigawa, Yasuhiro},
  journal={arXiv preprint arXiv:2604.21182},
  year={2026}
}

@article{phototourism,
  title={Image matching across wide baselines: From paper to practice},
  author={Jin, Yuhe and Mishkin, Dmytro and Mishchuk, Anastasiia and Matas, Jiri and Fua, Pascal and Yi, Kwang Moo and Trulls, Eduard},
  journal={International Journal of Computer Vision},
  volume={129},
  number={2},
  pages={517--547},
  year={2021},
  publisher={Springer}
}

@inproceedings{nerfw,
  title     = {{NeRF} in the Wild: Neural Radiance Fields for Unconstrained Photo Collections},
  author    = {Martin-Brualla, Ricardo and Radwan, Noha and Sajjadi, Mehdi S. M. and Barron, Jonathan T. and Dosovitskiy, Alexey and Duckworth, Daniel},
  booktitle = {IEEE/CVF Conference on Computer Vision and Pattern Recognition (CVPR)},
  year      = {2021}
}

@article{depthanything3,
  title   = {Depth Anything 3: Recovering the Visual Space from Any Views},
  author  = {Lin, Haotong and Chen, Sili and Liew, Junhao and Chen, Donny Y. and Li, Zhenyu and Shi, Guang and Feng, Jiashi and Kang, Bingyi},
  journal = {arXiv preprint arXiv:2511.10647},
  year    = {2025}
}

@article{jocher2023ultralytics,
  title={Ultralytics yolo},
  author={Jocher, Glenn and Chaurasia, Ayush and Qiu, Jing},
  journal={Zenodo},
  year={2023}
}

@inproceedings{ling2024dl3dv,
  title={Dl3dv-10k: A large-scale scene dataset for deep learning-based 3d vision},
  author={Ling, Lu and Sheng, Yichen and Tu, Zhi and Zhao, Wentian and Xin, Cheng and Wan, Kun and Yu, Lantao and Guo, Qianyu and Yu, Zixun and Lu, Yawen and others},
  booktitle={2024 IEEE/CVF Conference on Computer Vision and Pattern Recognition (CVPR)},
  pages={22160--22169},
  year={2024},
  organization={IEEE}
}

@inproceedings{vggt,
  title     = {{VGGT}: Visual Geometry Grounded Transformer},
  author    = {Wang, Jianyuan and Chen, Minghao and Karaev, Nikita and Vedaldi, Andrea and Rupprecht, Christian and Novotny, David},
  booktitle = {IEEE/CVF Conference on Computer Vision and Pattern Recognition (CVPR)},
  year      = {2025},
  note      = {arXiv:2503.11651}
}

@article{kulhanek2024wildgaussians,
  title={Wildgaussians: 3d gaussian splatting in the wild},
  author={Kulhanek, Jonas and Peng, Songyou and Kukelova, Zuzana and Pollefeys, Marc and Sattler, Torsten},
  journal={arXiv preprint arXiv:2407.08447},
  year={2024}
}

@misc{alper2025wildcat3dappearanceawaremultiviewdiffusion,
      title={WildCAT3D: Appearance-Aware Multi-View Diffusion in the Wild}, 
      author={Morris Alper and David Novotny and Filippos Kokkinos and Hadar Averbuch-Elor and Tom Monnier},
      year={2025},
      eprint={2506.13030},
      archivePrefix={arXiv},
      primaryClass={cs.CV},
      url={https://arxiv.org/abs/2506.13030}, 
}

@article{kerbl20233d,
  title={3d gaussian splatting for real-time radiance field rendering.},
  author={Kerbl, Bernhard and Kopanas, Georgios and Leimk{\"u}hler, Thomas and Drettakis, George and others},
  journal={ACM Trans. Graph.},
  volume={42},
  number={4},
  pages={139--1},
  year={2023}
}

@article{jin2024lvsm,
  title={Lvsm: A large view synthesis model with minimal 3d inductive bias},
  author={Jin, Haian and Jiang, Hanwen and Tan, Hao and Zhang, Kai and Bi, Sai and Zhang, Tianyuan and Luan, Fujun and Snavely, Noah and Xu, Zexiang},
  journal={arXiv preprint arXiv:2410.17242},
  year={2024}
}

@inproceedings{szymanowicz2026lagernvs,
  title={LagerNVS: Latent geometry for fully neural real-time novel view synthesis},
  author={Szymanowicz, Stanislaw and Chen, Minghao and Wang, Jianyuan and Rupprecht, Christian and Vedaldi, Andrea},
  booktitle={Proceedings of the IEEE/CVF Conference on Computer Vision and Pattern Recognition},
  pages={15443--15453},
  year={2026}
}

@article{jiang2025anysplat,
  title={Anysplat: Feed-forward 3d gaussian splatting from unconstrained views},
  author={Jiang, Lihan and Mao, Yucheng and Xu, Linning and Lu, Tao and Ren, Kerui and Jin, Yichen and Xu, Xudong and Yu, Mulin and Pang, Jiangmiao and Zhao, Feng and others},
  journal={ACM Transactions on Graphics (TOG)},
  volume={44},
  number={6},
  pages={1--16},
  year={2025},
  publisher={ACM New York, NY, USA}
}

@article{xu2024wild,
  title={Wild-gs: Real-time novel view synthesis from unconstrained photo collections},
  author={Xu, Jiacong and Mei, Yiqun and Patel, Vishal M},
  journal={Advances in Neural Information Processing Systems},
  volume={37},
  pages={103334--103355},
  year={2024}
}

@inproceedings{zhang2024gaussian,
  title={Gaussian in the wild: 3d gaussian splatting for unconstrained image collections},
  author={Zhang, Dongbin and Wang, Chuming and Wang, Weitao and Li, Peihao and Qin, Minghan and Wang, Haoqian},
  booktitle={European Conference on Computer Vision},
  pages={341--359},
  year={2024},
  organization={Springer}
}

@article{blondel2008fast,
  title={Fast unfolding of communities in large networks},
  author={Blondel, Vincent D and Guillaume, Jean-Loup and Lambiotte, Renaud and Lefebvre, Etienne},
  journal={Journal of statistical mechanics: theory and experiment},
  volume={2008},
  number={10},
  pages={P10008},
  year={2008}
}

@inproceedings{duisterhof2025mast3r,
  title={Mast3r-sfm: a fully-integrated solution for unconstrained structure-from-motion},
  author={Duisterhof, Bardienus Pieter and Zust, Lojze and Weinzaepfel, Philippe and Leroy, Vincent and Cabon, Yohann and Revaud, Jerome},
  booktitle={2025 International Conference on 3D Vision (3DV)},
  pages={1--10},
  year={2025},
  organization={IEEE}
}

@inproceedings{xiangli2025doppelgangers++,
  title={Doppelgangers++: Improved visual disambiguation with geometric 3d features},
  author={Xiangli, Yuanbo and Cai, Ruojin and Chen, Hanyu and Byrne, Jeffrey and Snavely, Noah},
  booktitle={2025 IEEE/CVF Conference on Computer Vision and Pattern Recognition (CVPR)},
  pages={27166--27175},
  year={2025},
  organization={IEEE}
}

@inproceedings{zhang2018unreasonable,
  title={The unreasonable effectiveness of deep features as a perceptual metric},
  author={Zhang, Richard and Isola, Phillip and Efros, Alexei A and Shechtman, Eli and Wang, Oliver},
  booktitle={2018 IEEE/CVF conference on computer vision and pattern recognition},
  pages={586--595},
  year={2018},
  organization={IEEE}
}

@article{vaswani2017attention,
  title={Attention is all you need},
  author={Vaswani, Ashish and Shazeer, Noam and Parmar, Niki and Uszkoreit, Jakob and Jones, Llion and Gomez, Aidan N and Kaiser, {\L}ukasz and Polosukhin, Illia},
  journal={Advances in neural information processing systems},
  volume={30},
  year={2017}
}
\bibliographystyle{iclr2027_conference}

\newpage
\appendix

\section*{\protect \centering Appendix}

\section{Training details}
\label{app:training}

Wild-NVS is initialized from the released LagerNVS General checkpoint and trained for 125K steps. The pretrained VGGT weights remain frozen, with LoRA adapters of rank 16 and scaling parameter $\alpha=32$ applied to attention query/key/value and output projections and both MLP layers in every frame and global attention block. The decoder, encoder projection layers and camera MLP, appearance encoder, transient head, and transient token are trained fully. Table~\ref{tab:training} lists the hyperparameters.

\begin{table}[htbp]
\centering\small
\caption{Model training hyperparameters. The head and transient token begin their warm-ups in phases 2 and 3, respectively.}
\begin{tabular}{ll}
\toprule
Setting & Value \\
\midrule
Optimizer & AdamW, $\beta=(0.9,0.95)$ \\
Weight decay & $0.05$; zero for LoRA \\
Gradient-norm clipping & $3.0$ \\
Learning rate, decoder and appearance encoder & $10^{-5}$ \\
Learning rate, LoRA & $10^{-4}$ \\
Learning rate, transient head and transient token & $10^{-4}$ \\
Learning-rate schedule & 3k-step warm-up, cosine decay \\
Head/token warm-up at activation & 500 steps \\
\midrule
Source views & 2--8 \\
Sampling weights for [2, 3, 4, 5, 6, 7, 8] sources & $16:4:16:4:8:2:8$ \\
Target views per sample & 2 \\
Training image resolution & $512\times512$ \\
Source-camera conditioning withheld & Probability $0.2$ \\
Appearance embedding dropout & Probability $0.3$ \\
\midrule
L2 / perceptual / transient loss weights & $1.0\,/\,0.5\,/\,1.0$ \\
Perceptual network & VGG-19 \\
Transient threshold $\delta$ for target masking & $0.5$ \\
Target-mask dilation radius & 2 pixels at $256\times256$ \\
Minimum supervised fraction per target & $5\%$ \\
\bottomrule
\end{tabular}
\label{tab:training}
\end{table}

Each sample supervises the view-set target and one randomly selected source view. Sources are sampled without replacement around a stored seed pair as described in Section~\ref{sec:wild-nvs-benchmark}. If a requested source count exceeds the available candidates, all candidates are included and the remaining slots repeat uniformly sampled candidates. The resulting context is shuffled. \par

The transient head's last convolution is initialized with weights drawn from $\mathcal{N}(0,0.01^2)$ and bias $\mathrm{logit}(0.027)$, so its initial predictions approximate the transient fraction among labeled pixels. From phase 2 onward, the objective is $\mathcal{L}_{\mathrm{photo}}+\lambda_{\mathrm{t}}\mathcal{L}_{\mathrm{t}}$, with $\lambda_{\mathrm{t}}=1$. Target masking is activated only in phase 3.

For the photometric loss in \eqref{eq:photo}, pixels with target transient probability at least $\delta$ are dilated and excluded. The resulting keep mask $\mathcal{K}$ is computed at $256\times256$ and upsampled by nearest-neighbor interpolation to the rendering resolution. A sample is excluded from the photometric loss if any target retains less than $5\%$ of its pixels. The separate, no-gradient target prediction pass follows Section~\ref{sec:training}.

\section{Additional results}
\label{app:results}

\subsection{Performance across source-view counts}
\label{app:view-count-results}

\begin{figure}[htbp]
    \centering
    \includegraphics[width=0.5\linewidth]{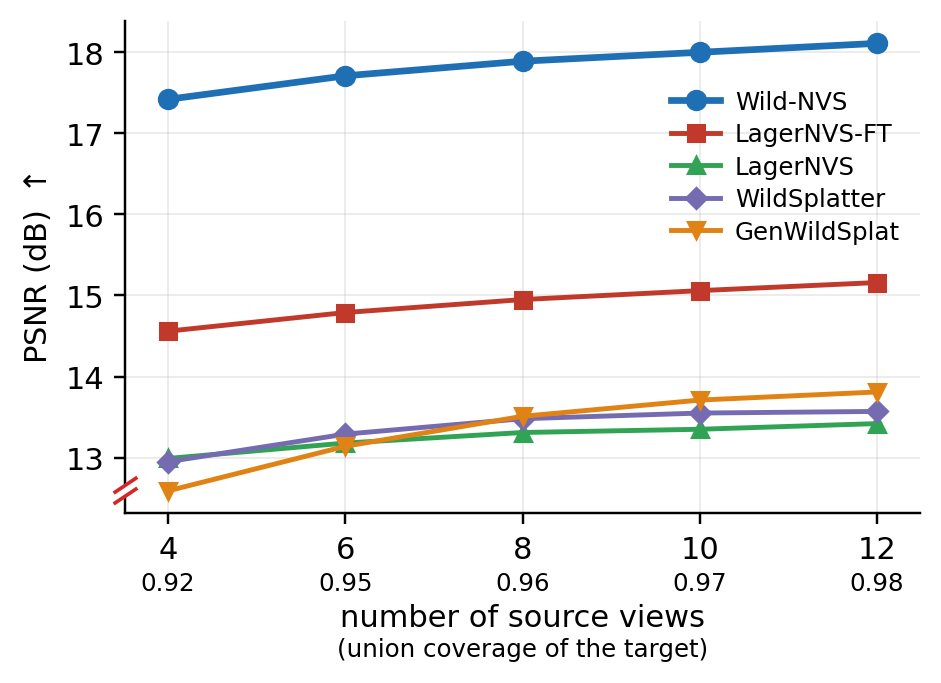}
    \caption{PSNR on the fixed-target Wild-NVS test benchmark as a function of the number of source views. The value below each view count is the mean joint coverage of the target by the served sources (Table~\ref{tab:paired-coverage}).}
    \label{fig:psnr-vs-view-count}
\end{figure}

The fixed-target protocol in Appendix~\ref{app:paired-benchmark} supports comparisons across 4, 6, 8, 10, and 12 source views on the same 1,048 test targets. The 10- and 12-view settings also evaluate source counts beyond the model's training range of 2--8 views. All methods show an increase in performance with increasing number of views as reported in Table~\ref{table:extende_wild-nvs_results}. However, since the union-coverage of the target saturates, the performance also saturates. Figure~\ref{fig:psnr-vs-view-count} shows PSNR for all methods as the number of source views grows.\par

We also report the ablation on the components across different numbers of source views in Table~\ref{table:supp_ablation_results} at 100K steps due to computational resource constraints. We notice that the benefit of the transient suppression mechanism (row 2) as compared to the appearance-only model (row 1) has the same trend throughout with a comparable or slightly higher PSNR and LPIPS, and a minor drop in SSIM. 
\begin{table}[tb]
    \centering\small
    \caption{Quantitative results on the Wild-NVS dataset across varying source view counts.}
    \vspace{-0.5em}
    \resizebox{0.85\columnwidth}{!}{%
    \begin{tabular}{ll ccccc}
        \toprule
        Method & Metric & 4 Views & 6 Views & 8 Views & 10 Views & 12 Views \\
        \midrule
        \multirow{3}{*}{LagerNVS (CVPR$^\prime$26)} 
            & PSNR $\uparrow$  & 12.99 & 13.18 & 13.31 & 13.35 & 13.42 \\
            & SSIM $\uparrow$  & 0.448 & 0.451 & 0.452 & 0.453 & 0.454 \\
            & LPIPS $\downarrow$& 0.654 & 0.641 & 0.633 & 0.628 & 0.623 \\
        \midrule
        \multirow{3}{*}{LagerNVS-FT} 
            & PSNR $\uparrow$  & 14.64 & 14.88 & 15.04 & 15.16 & 15.25 \\
            & SSIM $\uparrow$  & 0.488 & 0.497 & 0.503 & 0.507 & 0.510 \\
            & LPIPS $\downarrow$ & 0.520 & 0.500 & 0.488 & 0.479 & 0.473 \\
        \midrule
        \multirow{3}{*}{GenWildSplat (CVPR$^\prime$26)} 
            & PSNR $\uparrow$  & 12.59 & 13.14 & 13.51 & 13.71 & 13.81 \\
            & SSIM $\uparrow$  & 0.377 & 0.387 & 0.396 & 0.402 & 0.406 \\
            & LPIPS $\downarrow$& 0.630 & 0.621 & 0.616 & 0.615 & 0.614 \\
        \midrule
        \multirow{3}{*}{WildSplatter} 
            & PSNR $\uparrow$  & 12.95 & 13.29 & 13.48 & 13.55 & 13.57 \\
            & SSIM $\uparrow$  & 0.366 & 0.381 & 0.390 & 0.393 & 0.396 \\
            & LPIPS $\downarrow$& 0.607 & 0.600 & 0.597 & 0.596 & 0.595 \\
        \midrule
        \rowcolor{blue!15} 
            & PSNR $\uparrow$  & \textbf{17.37} & \textbf{17.65} & \textbf{17.81} & \textbf{17.91} & \textbf{18.01} \\
        \rowcolor{blue!15} 
        \multirow{-2}{*}{Wild-NVS}
            & SSIM $\uparrow$  & \textbf{0.523} & \textbf{0.532} & \textbf{0.537} & \textbf{0.541} & \textbf{0.543} \\
        \rowcolor{blue!15} 
            & LPIPS $\downarrow$& \textbf{0.463} & \textbf{0.445} & \textbf{0.434} & \textbf{0.426} & \textbf{0.420} \\
        \bottomrule
    \end{tabular}
    }
    \label{table:extende_wild-nvs_results}
\end{table}
\begin{table}[tb]
    \centering\small
    \caption{Component ablation across varying source view counts. Reported at 100K steps due to compute resource constraints.}
    \label{table:supp_ablation_results}
    \vspace{-0.5em}
    \resizebox{0.95\linewidth}{!}{%
    \begin{tabular}{c l l c ccccc}
        \toprule
        Row & Method & Metric & Avg. & 4 Views & 6 Views & 8 Views & 10 Views & 12 Views \\
        \midrule
        \multirow{3}{*}{0} & \multirow{3}{*}{LagerNVS-FT} 
            & PSNR $\uparrow$   & 14.98 & 14.61 & 14.85 & 15.03 & 15.17 & 15.28 \\
            & & SSIM $\uparrow$   & 0.503 & 0.490 & 0.499 & 0.505 & 0.510 & 0.513 \\
            & & LPIPS $\downarrow$ & 0.488 & 0.517 & 0.497 & 0.484 & 0.475 & 0.468 \\
        \midrule
        \multirow{3}{*}{1} & \multirow{3}{*}{+ Appearance encoder} 
            & PSNR $\uparrow$   & 17.48 & \textbf{17.15} & 17.40 & \textbf{17.55} & 17.63 & 17.71 \\
            & & SSIM $\uparrow$   & \textbf{0.527} & \textbf{0.518} & \textbf{0.525} & \textbf{0.529} & \textbf{0.531} & \textbf{0.533} \\
            & & LPIPS $\downarrow$ & 0.459 & 0.482 & 0.465 & 0.455 & 0.448 & 0.443 \\
        \midrule
        \multirow{3}{*}{2} & \multirow{3}{*}{+ Transient suppression} 
            & PSNR $\uparrow$   & \textbf{17.49} & \textbf{17.15} & \textbf{17.41} & \textbf{17.55} & \textbf{17.64} & \textbf{17.72} \\
            & & SSIM $\uparrow$   & 0.518 & 0.509 & 0.516 & 0.520 & 0.522 & 0.525 \\
            & & LPIPS $\downarrow$ & \textbf{0.450} & \textbf{0.474} & \textbf{0.457} & \textbf{0.447} & \textbf{0.440} & \textbf{0.434} \\
        \bottomrule
    \end{tabular}%
    }
\end{table}

\subsection{Transient suppression}
\label{app:transient-results}


To quantify the transient mitigation that is not reflected by the evaluated metrics, we perform a visual assessment as reported in the main paper. We pair the full-model and appearance-only predictions for the same target and source views. The reviewer receives only the predictions, with the full model presented as A and the appearance-only ablation as B. We query GPT-6 Astra with the following prompt:

\begin{quote}\small
\texttt{Compare these two renders of the same viewpoint. Treat the first image as A and the second image as B. Look for any transient objects rendered into the image in a ghost-like fashion, such as translucent silhouettes, partial bodies of people, or vehicle fragments. Look for visible ghost-like remnants, not ordinary blur, lighting/color differences, shadows, reflections, intact solid objects, or a body merely cropped by the image boundary. Do not assume either image is better. Respond with `0' if neither has ghost-like content, `1' if A has ghost-like content but not B, `2' if B has ghost-like content but not A, and `3' if both have ghost-like content. Respond with one digit only.}
\end{quote}

Each reviewed pair receives one label: neither rendering contains a transient artifact,
only the full model, only the appearance-only model, or both. We evaluate 1{,}626 pairs,
using the number of reviewed pairs as the denominator. The full model is always
presented as A and the appearance-only model as B. Since the order was not randomized,
the GPT-6 Astra labels may contain an order bias, which motivates the human validation
below. GPT-6 Astra flags an artifact only in the appearance-only rendering in 8.8\% of
pairs and only in the full model in 0.2\% (Table~\ref{table:gpt-labels}). \par

\textbf{Human validation.} To validate these labels, we ran a human study on 120 of the
1{,}626 pairs. We sampled pairs to over-represent those flagged by GPT-6 Astra and
reweighted the resulting rates to the full set. Raters saw the two renderings side by
side, in random order and without method names, and answered the same question as
GPT-6 Astra. Eight raters provided 244 judgments in total. Table~\ref{table:human-val}
reports agreement and the estimated artifact rates. GPT-6 Astra agrees with human raters
nearly as often as raters agree with each other. Both find artifacts more often in the
appearance-only model: human raters flag 18.0\% of appearance-only renderings versus
7.7\% for the full model (percentage point difference 95\% CI 4.1--16.9). GPT-6 Astra shows
the same trend but flags fewer artifacts for both models (10.2\% vs.\ 1.6\%), so we
treat its rates as a lower bound. \par

\begin{figure}[htbp]
    \centering
    \includegraphics[width=0.93\linewidth]{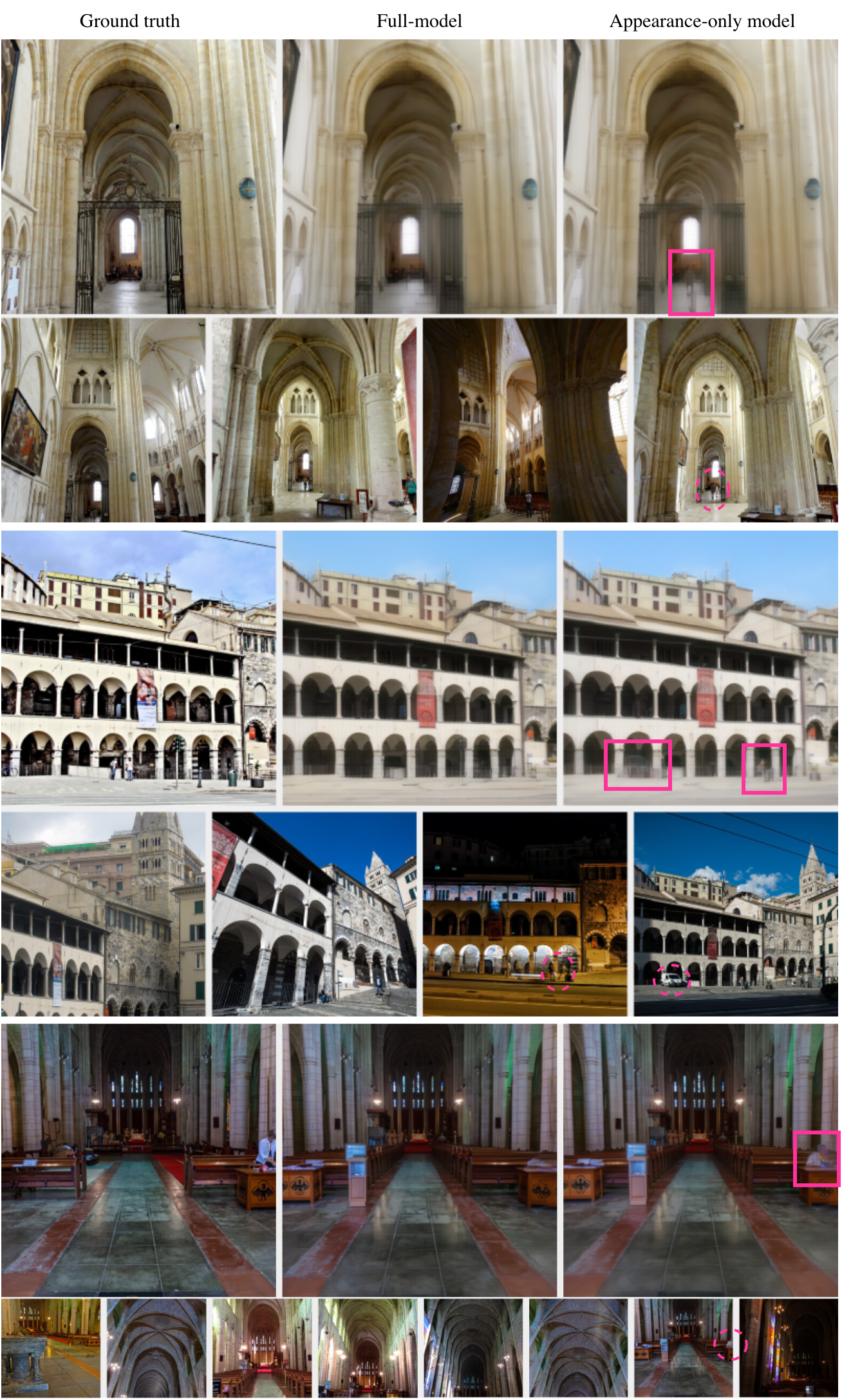}
    \caption{Examples of transient suppression ablation including source views. Each pair of rows show the ground truth view, the render from the full-model, and the render from the appearance-only model followed by the source views in the second row.}
    \label{fig:transients-with-sources}
\end{figure}

\begin{figure}[htbp]
    \centering
    \includegraphics[width=\linewidth]{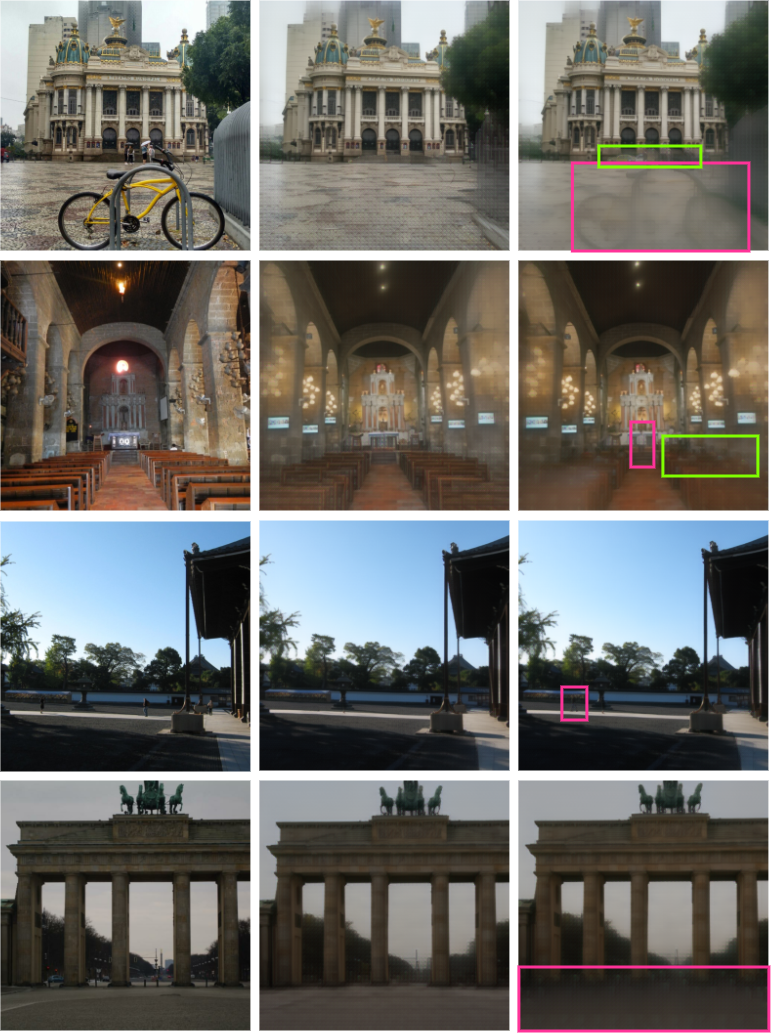}
    \caption{Examples of rendered views from the full-model (center) and the appearance-only model (right) compared to the Ground truth (left). The appearance-only model renders transient objects such as vehicles, bikes, people, and severely blurs the courtyard due to the presence of transient people often covering this region.The highlighted regions denote transient artifacts in the rendering of the appearance-only model.}
    \label{fig:transient-pairs-supp}
\end{figure}

We present examples of such transient artifacts in
Figure~\ref{fig:transients-with-sources}, with the source views for reference; a dashed
pink oval highlights transient content that seeps into the rendering. Additional
rendering pairs are shown in Figure~\ref{fig:transient-pairs-supp}.

\subsubsection{Transient suppression on input views}
\label{supp:transient-suppression}

To identify whether a transient in a source view is rendered in the target view, we need
to know where the transient would appear in the target view. Since a transient object
cannot be triangulated, this region cannot be determined in general. Instead, we render
one of the source views itself. We choose test cases with transients in their source
views and pick one source view containing transients as the target, excluding the first
context view, as it sets the camera frame of the scene. The model receives all source
views, including the chosen one, and renders the chosen view. Since the target is a source
image, its transient region is known exactly from our transient labels, and we compute
the metrics separately in the transient and non-transient regions. In the transient
region the ground truth contains the transient, so a model that suppresses it scores
lower there.

\textbf{Setup.} We filter test cases with at least one source view, other than the first,
with 5--50\% of its area labelled transient, and manually select 50 cases where the transient labels are accurate, choosing one source view per case as the target.
Since the target view is also an input, we do not pass the source camera poses to limit
the shortcut of copying the input. The non-transient region excludes an 8-pixel band
around each transient, obtained by dilating the transient mask, and is evaluated with
PSNR on the remaining pixels and the SSIM and LPIPS maps averaged over them. The transient
region is the undilated mask. We compare the appearance-only model (Wild-NVS-A) and the
full model (Wild-NVS), both at 100K steps, with the appearance conditioning taken
from the target view, as in all our evaluations, and from the first source view.

\begin{table}[t]
\centering
\caption{Transient suppression ablation on rendered source views.}
\label{table:transient-probe}
\resizebox{\linewidth}{!}{
\begin{tabular}{llcccccc}
\toprule
& & \multicolumn{3}{c}{Non-transient} & \multicolumn{3}{c}{Transient} \\
\cmidrule(lr){3-5}\cmidrule(lr){6-8}
Appearance input & Method & PSNR$\uparrow$ & SSIM$\uparrow$ & LPIPS$\downarrow$ & PSNR$\downarrow$ & SSIM$\downarrow$ & LPIPS$\uparrow$ \\
\midrule
Target view       & Wild-NVS-A & 29.02 & 0.859 & 0.120 & 27.59 & 0.848 & 0.130 \\
Target view       & Wild-NVS   & 28.23 & 0.856 & 0.126 & 14.18 & 0.303 & 0.598 \\
\midrule
First source view & Wild-NVS-A & 17.11 & 0.618 & 0.418 & 16.34 & 0.429 & 0.502 \\
First source view & Wild-NVS   & 17.02 & 0.629 & 0.392 & 12.22 & 0.232 & 0.705 \\
\bottomrule
\end{tabular}}
\end{table}

Table~\ref{table:transient-probe} reports the results. For Wild-NVS-A,
the metrics are comparable in both regions, i.e., it renders the transients present in its
input. Wild-NVS instead drops significantly in the transient region, by 13.4\,dB PSNR, while the non-transient region stays close
to the appearance-only model. The minor drop in the non-transient region comes from the
token-level suppression permeating into neighboring pixels. Widening the excluded band to
16 pixels (about one token) reduces the gap from 0.8\,dB to 0.5\,dB. With the same weights
and the suppression disabled (by setting the predicted transient probability to zero at
inference), the full model renders the transients again (transient-region
PSNR 27.8\,dB vs.\ 14.2\,dB with suppression), confirming that the effect comes from the
learned transient embedding.

\begin{figure}
    \centering
    \includegraphics[width=\linewidth]{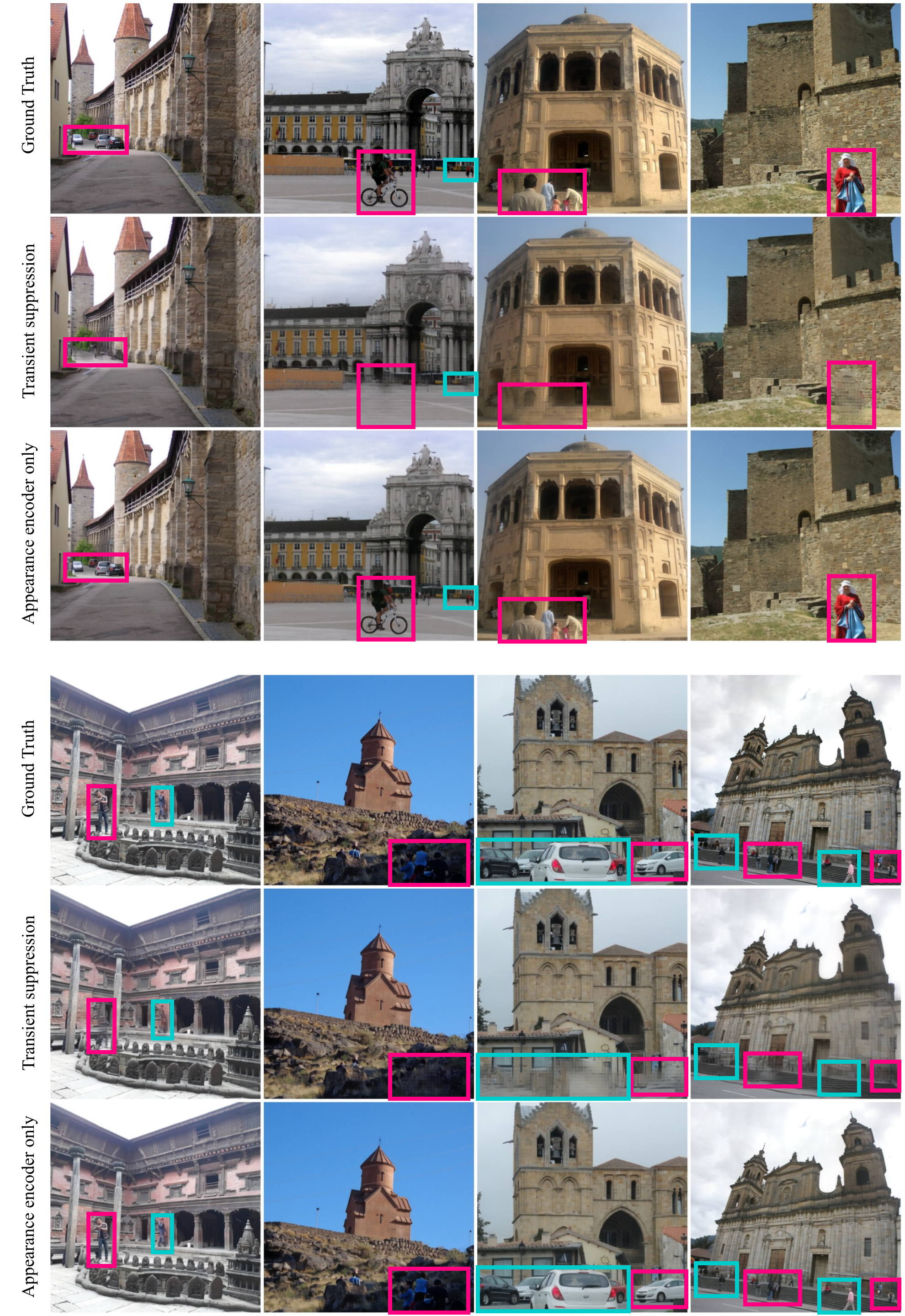}
    \caption{Qualitative examples of transient suppression on input views across eight test cases (shown in two four-column blocks). Within each block, each column corresponds to a single example, and the rows from top to bottom show the ground-truth view, the full model with transient suppression, and the appearance-only model. Highlighted boxes indicate transient regions: the appearance-only model reconstructs the transient objects in place, whereas the full model suppresses them.}
    \label{fig:sourcev-transient}
\end{figure}

When the appearance conditioning is taken from the first source view, both models drop
in both regions, as the target appearance is no longer available, and the trend remains the same. Wild-NVS scores 4.1\,dB lower in the transient region
while the non-transient region is on par, confirming that the suppression does not rely on
the appearance embedding of the target. We visualize qualitative examples of transient suppression when rendering a source view in Figure~\ref{fig:sourcev-transient}.




\begin{table}[htb]
    \centering\small
    \begin{minipage}[t]{0.44\linewidth}
        \centering
        \caption{GPT-6 Astra transient labels.}
        \label{table:gpt-labels}
        \begin{tabular}{l r}
            \toprule
            Artifacts in & Pairs \\
            \midrule
            Neither & 89.61\% \\
            Full model only & 0.18\% \\
            Appearance-only only & 8.79\% \\
            Both & 1.41\% \\
            \bottomrule
        \end{tabular}
    \end{minipage}\hfill
    \begin{minipage}[t]{0.54\linewidth}
        \centering
        \caption{Human validation of GPT-6 Astra labels.}
        \label{table:human-val}
        \begin{tabular}{l c c}
            \toprule
             & App.-only & Full \\
            \midrule
            GPT-6--human agreement & 66\% & 81\% \\
            Human--human agreement & 73\% & 81\% \\
            \midrule
            Artifact rate, human & 18.0\% & 7.7\% \\
            Artifact rate, GPT-6 & 10.2\% & 1.6\% \\
            \bottomrule
        \end{tabular}
    \end{minipage}
\end{table}

\section{Appearance encoder architecture}
\label{app:appearance}

Table~\ref{tab:appearance-encoder} details the encoder $\mathcal{A}_\theta$ in Section~\ref{sec:appearance modeling}. Each convolutional block contains a $3\times3$ convolution with stride 1, padding 1, and no bias, followed by BatchNorm, ReLU, and $2\times2$ max pooling with stride 2. Global average pooling reduces the final feature map to an eight-dimensional code; the MLP maps this code to the decoder dimension $d=768$. Feature injection follows \eqref{eq:app-inject}.

\begin{table}[htbp]
\centering\small
\caption{Appearance encoder for a $512\times512$ conditioning image. Global average pooling also permits other input resolutions without changing the MLP.}
\begin{tabular}{lrr}
\toprule
Operation & Output channels & Spatial resolution \\
\midrule
Conditioning image & 3 & $512\times512$ \\
Convolutional block 1 & 64 & $256\times256$ \\
Convolutional block 2 & 64 & $128\times128$ \\
Convolutional block 3 & 128 & $64\times64$ \\
Convolutional block 4 & 64 & $32\times32$ \\
Convolutional block 5 & 16 & $16\times16$ \\
Convolutional block 6 & 8 & $8\times8$ \\
Convolutional block 7 & 8 & $4\times4$ \\
Global average pooling & 8 & $1\times1$ \\
Linear $8\to768$; ReLU & 768 & --- \\
Linear $768\to768$; LayerNorm & 768 & --- \\
\bottomrule
\end{tabular}
\label{tab:appearance-encoder}
\end{table}

\section{Transient supervision and prediction}
\label{app:labels}

\subsection{Label construction settings}

We use YOLOv8x-seg~\citep{jocher2023ultralytics} at an inference size of 1,024 pixels, with non-maximum-suppression IoU threshold $0.7$. Transient candidate classes are \textit{person, bicycle, car, motorcycle, bus, train, truck, backpack, umbrella, handbag, and suitcase}. Table~\ref{tab:label-settings} gives the thresholds used with the labeling rules in Section~\ref{sec:transient}.

\textbf{Persistence.} Relative density $\rho_m$ is the number of observed SfM points per pixel inside the eroded instance mask divided by the corresponding density over the full image. Only observations associated with a triangulated 3D point are counted. Track length is the number of images observing a 3D point; $\ell_m$ is the median over points observed within the eroded mask, and $\bar\ell$ is the median over all 3D points in the reconstruction. Candidates with no such observations remain transient.

The instance mask is eroded by four pixels to reduce contamination from background points along its boundary; erosion is reduced if it would empty the mask. The area gate $A_{\min}$ applies to the instance mask before erosion. Persistent-instance ignore labels take precedence where they overlap transient candidates.

\textbf{Sky and static-label boundaries.} Sky masks come from the sky head of Depth Anything~3's metric model, DA3METRIC-LARGE~\citep{depthanything3}, with probability threshold $0.5$. Inference uses the full image resized to a 504-pixel long side, with dimensions rounded to multiples of 14; predictions are mapped back to the image. For the static-label rule in the main paper, the SfM observations in $\mathcal{P}$ are dilated by five pixels, and the exclusion mask $\mathcal{T}$ contains all movable-class detections with confidence at least $0.10$, dilated by eight pixels. These conservative exclusions prevent uncertain instance boundaries from being labeled static.

\begin{table}[b]
\centering\small
\caption{Label-construction settings. Pixel areas and radii refer to the original image resolution, before the training crop and resize. The notation $A_{\min}$, $\rho_{\min}$, and $\Delta\ell$ follows \eqref{eq:persistent}.}
\begin{tabular}{lr}
\toprule
Setting & Value \\
\midrule
Transient candidate confidence & $\ge0.25$ \\
Instance area gate $A_{\min}$, before erosion & 300 pixels \\
Relative SfM density threshold $\rho_{\min}$ & $0.5$ \\
Track-length offset $\Delta\ell$ & 2 observations \\
Persistence-mask erosion radius & 4 pixels \\
Sky probability threshold & $0.5$ \\
SfM-point dilation radius for static labels & 5 pixels \\
\bottomrule
\end{tabular}
\label{tab:label-settings}
\end{table}

\textbf{Label statistics.} Across all 441,119 images, averaged over the corpus, $1.66\%$ of pixels are labeled transient, $58.86\%$ static, and $0.77\%$ ignore, the latter being persistent candidates. The remaining ${\sim}38.7\%$ also take the ignore label, which is excluded from the transient-head loss. 

\subsection{Transient prediction head}
\label{app:transient-head}

Table~\ref{tab:transient-head} specifies the head $\Phi$ of \eqref{eq:head}. Its input is the detached, multiview-aggregated VGGT patch feature map. The encoder processes a $518\times518$ image with $14\times14$ patches, producing a $37\times37$ grid. The head outputs transient probabilities at $256\times256$, matching the supervision labels. \par

\textbf{Pooling to source tokens.} To obtain $\bar u_{i,t}$ in \eqref{eq:modulation}, we map pixels of the probability map back to their corresponding encoder-patch footprints and average within each footprint. The mapping accounts for the three-pixel border trim of the unpadded convolutions and the factor-two downsampling. 
Applying this correspondence on both axes gives the pixel set averaged for each token.

\begin{figure}[!h]
    \centering
    \includegraphics[width=0.95\linewidth]{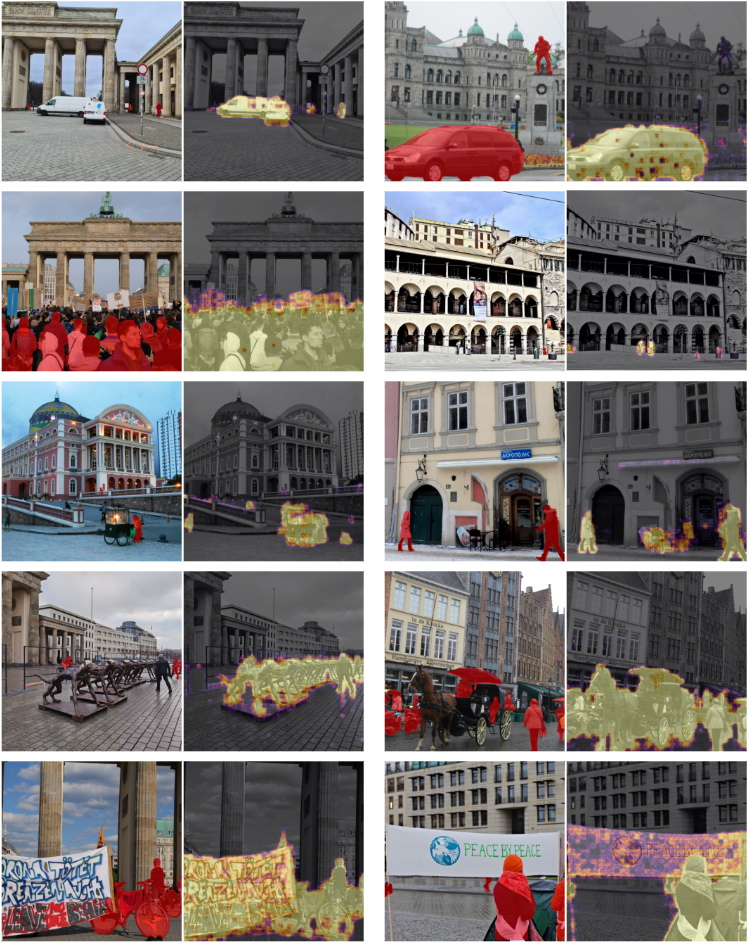}
    \caption{Comparison of the transient labels available with the output of the transient prediction head. The red masks on the left image of each pair denote the transient labels. The learned head better captures transients, overcoming missing or erroneous labels.}
    \label{fig:transient-pred-outputs}
\end{figure}

\begin{table}[htbp]
\centering\small
\caption{Transient prediction head. Linear projection is applied independently to each patch token. The loss uses the pooled logits directly; the sigmoid produces probabilities for feature suppression.}
\begin{tabular}{lrr}
\toprule
Operation & Output channels & Spatial resolution \\
\midrule
VGGT patch features & 2,048 & $37\times37$ \\
LayerNorm; linear projection & 784 & $37\times37$ \\
Pixel shuffle ($\times14$); ReLU & 4 & $518\times518$ \\
$3\times3$ convolution, no padding; ReLU & 8 & $516\times516$ \\
$5\times5$ convolution, no padding & 1 & $512\times512$ \\
$2\times2$ max pooling, stride 2 & 1 & $256\times256$ \\
Sigmoid & 1 & $256\times256$ \\
\bottomrule
\end{tabular}
\label{tab:transient-head}
\end{table}

\textbf{Supervision.} For an example with $V$ source views, the transient head is trained with the binary cross-entropy
\begin{equation}
\mathcal{L}_{\mathrm{t}} \;=\; -\frac{1}{|\Omega|} \sum_{i=1}^{V} \left( \sum_{p \in \mathcal{M}_{\mathrm{trans},i}} \log u_i(p) \;+\; \sum_{p \in \mathcal{M}_{\mathrm{static},i}} \log \big(1 - u_i(p)\big) \right),
\label{eq:transient-loss}
\end{equation}
where $\Omega=\bigcup_{i=1}^{V}\big(\mathcal{M}_{\mathrm{trans},i}\cup\mathcal{M}_{\mathrm{static},i}\big)$ contains the labeled pixels of all source views. No gradient from this loss enters the encoder because the input features are detached. Optimization settings are given in Appendix~\ref{app:training}. \par

Figure~\ref{fig:transient-pred-outputs} compares the supervision labels against the probability maps predicted by the transient head. The learned head corrects both missed detections and false positives in the supervision labels (rows 1–2). Moreover, because it operates on multiview-aggregated features, it generalizes beyond the object categories used to construct the supervision labels, successfully identifying transient carts and outdoor seating (row 3), temporary installations and horse-drawn carriages (row 4), and banners (row 5).

\section{Wild-NVS dataset details}
\label{app:dataset}

This section gives the settings and statistics accompanying the view-set construction in Section~\ref{sec:wild-nvs-benchmark}.

\subsection{Source data and covisibility}

MegaDepth-X~\citep{megadepthx} provides registered internet photographs, camera parameters, sparse SfM geometry, and dense MVS depth maps. Its reconstruction pipeline uses MASt3R-SfM~\citep{duisterhof2025mast3r} with Doppelgangers++~\citep{xiangli2025doppelgangers++} to disambiguate visually similar structures, rejects faulty reconstructions through manual verification, and refines the MVS depth to reduce erroneous geometry and transient artifacts. We use these reconstructions and depth maps as inputs to our view-set construction. The release used here contains 441,119 images in 1,868 reconstructions from 1,633 landmarks; 439,705 images have MVS depth.

We evaluate the covisibility test in \eqref{eq:covis} with log-depth tolerance $\tau=0.05$. Depth maps are resized by nearest-neighbor sampling to $256\times256$, with camera intrinsics scaled accordingly. Covisibility is computed across each reconstruction. Reconstruction communities are obtained with Louvain community detection~\citep{blondel2008fast} on a graph whose edges link views sharing at least 50 reconstructed 3D points, weighted by the number of shared points; they are used only to distribute benchmark targets across groups of views.

\subsection{Geometric criteria and selection settings}

\textbf{Near-duplicate views.} Let $\mathbf{c}_a$ denote the camera center of view $a$, $\mathbf{v}_a$ its unit optical-axis direction, and $d_t$ the median valid depth of target $t$. We use the baseline angle $\theta_t(a,b)$, viewing-direction angle $\phi(a,b)$, and focal-length ratio $r_f(a,b)$:
\begin{equation}
\begin{aligned}
\theta_t(a,b) &= \frac{\|\mathbf{c}_a-\mathbf{c}_b\|_2}{d_t},
&\phi(a,b) &= \arccos(\mathbf{v}_a^\top\mathbf{v}_b),\\
r_f(a,b) &= \frac{\max(\bar f_a,\bar f_b)}{\min(\bar f_a,\bar f_b)},
&\bar f_a &= \frac{f_{x,a}}{2x_{0,a}}.
\end{aligned}
\label{eq:dedup-geometry}
\end{equation}
Here $f_{x,a}$ is the horizontal focal length and $x_{0,a}$ the horizontal principal-point coordinate, so $2x_{0,a}$ approximates image width. The baseline angle is a small-angle proxy for the triangulation angle, computed in radians and converted to degrees for the thresholds below. Two views are near-duplicates when all three conditions hold: $\theta_t<1^\circ$, $\phi<2^\circ$, and $r_f<1.2$.

We remove candidates near-identical to the target, then suppress duplicates among the candidates, keeping the one with the highest forward covisibility. We also deduplicate accepted targets, keeping the view set with the most sources, with ties broken by target name. For this last comparison, the baseline normalization uses the mean of the two targets' median depths.

\textbf{Viewpoint spread and seeds.} The spread score used for source ordering in the main paper combines camera separation and viewing direction:
\begin{equation}
s_t(a,b)=\frac{\theta_t(a,b)}{0.35\,\mathrm{rad}}
       +0.5\,\frac{\phi(a,b)}{30^\circ}.
\label{eq:spread}
\end{equation}
The spread of a candidate relative to the selected set $S$ is $\min_{u\in S}s_t(a,u)$. The seed search considers the 32 candidates with highest individual coverage and maximizes $\mathrm{cov}(\{a,b\})+0.55s_t(a,b)$, where $\mathrm{cov}$ is the joint coverage defined in the main paper. It first requires pair coverage of at least $0.55$ and both seeds to have $\theta_t(a,t),\theta_t(b,t)\ge5^\circ$. If no pair qualifies, we relax the seed-to-target angle requirement; if no pair meets the coverage floor either, we select the pair with maximum coverage. Up to four qualifying seed pairs are stored for training sampling.

Table~\ref{tab:curation-params} specifies the remaining settings of the construction described in the main paper. The separation test is applied between the first $\min(8,m)$ sources of a list of length $m$, independently of the seed-to-target preference. Training sampling weights are the marginal coverage gain plus $0.55$ times spread at insertion, with a floor of $10^{-6}$; the first source uses its individual coverage.

\begin{table}[b]
\centering\small
\caption{Additional view-set construction settings. Coverage fractions use the target's valid-depth pixels as their denominator.}
\begin{tabular}{lr}
\toprule
Setting & Value \\
\midrule
Minimum target valid-depth fraction & $>0.15$ \\
Minimum new coverage during coverage expansion & $2\%$ \\
Coverage floor for the first up to eight sources & $80\%$ \\
Minimum pairwise baseline angle $\theta_t$ in that prefix & $5^\circ$ \\
Coverage weight / spread weight in combined scores & $1\,/\,0.55$ \\
\bottomrule
\end{tabular}
\label{tab:curation-params}
\end{table}

\subsection{Curation statistics}

Table~\ref{tab:curation-attrition} gives the number of views removed at each stage, and Table~\ref{tab:dataset-splits} gives the final split sizes. Across the accepted corpus, the median joint coverage of the first two, four, and eight sources is $89.4\%$, $95.1\%$, and $98.1\%$, respectively. For lists shorter than the requested prefix, these corpus statistics use all available sources. 

\begin{table}[htbp]
\centering\small
\caption{Curation attrition. Forward eligibility requires at least three candidates with $C_{ij}\ge0.20$ and target valid-depth fraction above $0.15$. Each surviving target defines one view set.}
\begin{tabular}{lrr}
\toprule
Stage & Removed & Remaining \\
\midrule
Input images & --- & 441,119 \\
Require MVS depth & 1,414 & 439,705 \\
Forward-covisibility and valid-depth eligibility & 206,095 & 233,610 \\
Require enough candidates after reverse-covisibility filtering & 3,875 & 229,735 \\
Require enough candidates after source deduplication & 1,044 & 228,691 \\
Joint-coverage test & 1,219 & 227,472 \\
Source-separation test & 31,485 & 195,987 \\
Target deduplication & 25,428 & 170,559 \\
\bottomrule
\end{tabular}
\label{tab:curation-attrition}
\end{table}

\begin{table}[htbp]
\centering\small
\caption{Full view-set pools. Benchmark cases are selected from the held-out pools.}
\begin{tabular}{lrrr}
\toprule
Split & Allocated landmarks & Reconstructions with view sets & View sets \\
\midrule
Training & 1,500 & 1,661 & 154,425 \\
Validation & 58 & 65 & 8,181 \\
Test & 75 & 79 & 7,953 \\
\midrule
Total & 1,633 & 1,805 & 170,559 \\
\bottomrule
\end{tabular}
\label{tab:dataset-splits}
\end{table}

\subsection{Fixed-target benchmark}
\label{app:paired-benchmark}

Following Section~\ref{sec:wild-nvs-benchmark}, we retain test view sets with at least twelve sources and sample up to three distinct targets uniformly without replacement from each reconstruction community. Views that belong to no community, because they share fewer than 50 points with every other view, form one additional group per reconstruction. This produces 1,048 cases from 390 groups across 73 test landmarks. All five source counts $\{4, 6, 8, 10, 12\}$ use these same targets and the corresponding prefixes of the stored source lists.

For model evaluation, we choose one anchor from the first four sources and keep it as the first index at every source count. The remaining sources are shuffled for each case and source count. This preserves the reference camera while allowing the source sets to grow from 4 to 6, 8, 10, and 12 views. Table~\ref{tab:paired-coverage} reports their mean target coverage. 

\subsection{PhotoTourism}

We use the official NeRF-W test images as targets and training images as candidate sources for Brandenburg Gate, Sacr\'e-C\oe{}ur, and Trevi Fountain. Covisibility is computed from the COLMAP reconstructions and cleaned MVS depth maps distributed with the Image Matching Challenge release of PhotoTourism~\citep{phototourism}. The candidate filtering, deduplication, and source-ordering procedure then follows Section~\ref{sec:wild-nvs-benchmark} unchanged. We serve six sources per target for comparison with the six-view setting of GenWildSplat~\citep{gupta2026generalizable}. The evaluation contains 10, 21, and 19 targets in the three scenes, respectively.

If strict construction rejects a test target, we retry with the target valid-depth-fraction threshold, seed-coverage floor, joint-coverage floor, and source-separation floor set to zero, and the minimum candidate count reduced to two. Forward and reverse covisibility thresholds and near-duplicate suppression are retained. Under this fallback, additions after the seed pair are selected by spread without the coverage-expansion phase. Only targets with at least six sources enter evaluation; positive target depth is still required to compute coverage.

\begin{table}[htbp]
\centering\small
\caption{Coverage on the fixed-target test benchmark, measured over target pixels with valid MVS depth. Targets are identical across columns and source sets are nested.}
\begin{tabular}{lrrrrr}
\toprule
Source views & 4 & 6 & 8 & 10 & 12 \\
\midrule
Test targets & 1,048 & 1,048 & 1,048 & 1,048 & 1,048 \\
Mean joint coverage (\%) & 91.57 & 94.74 & 96.17 & 97.13 & 97.77 \\
\bottomrule
\end{tabular}
\label{tab:paired-coverage}
\end{table}

\subsection{Samples from the Wild-NVS dataset}

\begin{figure}
    \centering
    \includegraphics[width=0.9\linewidth]{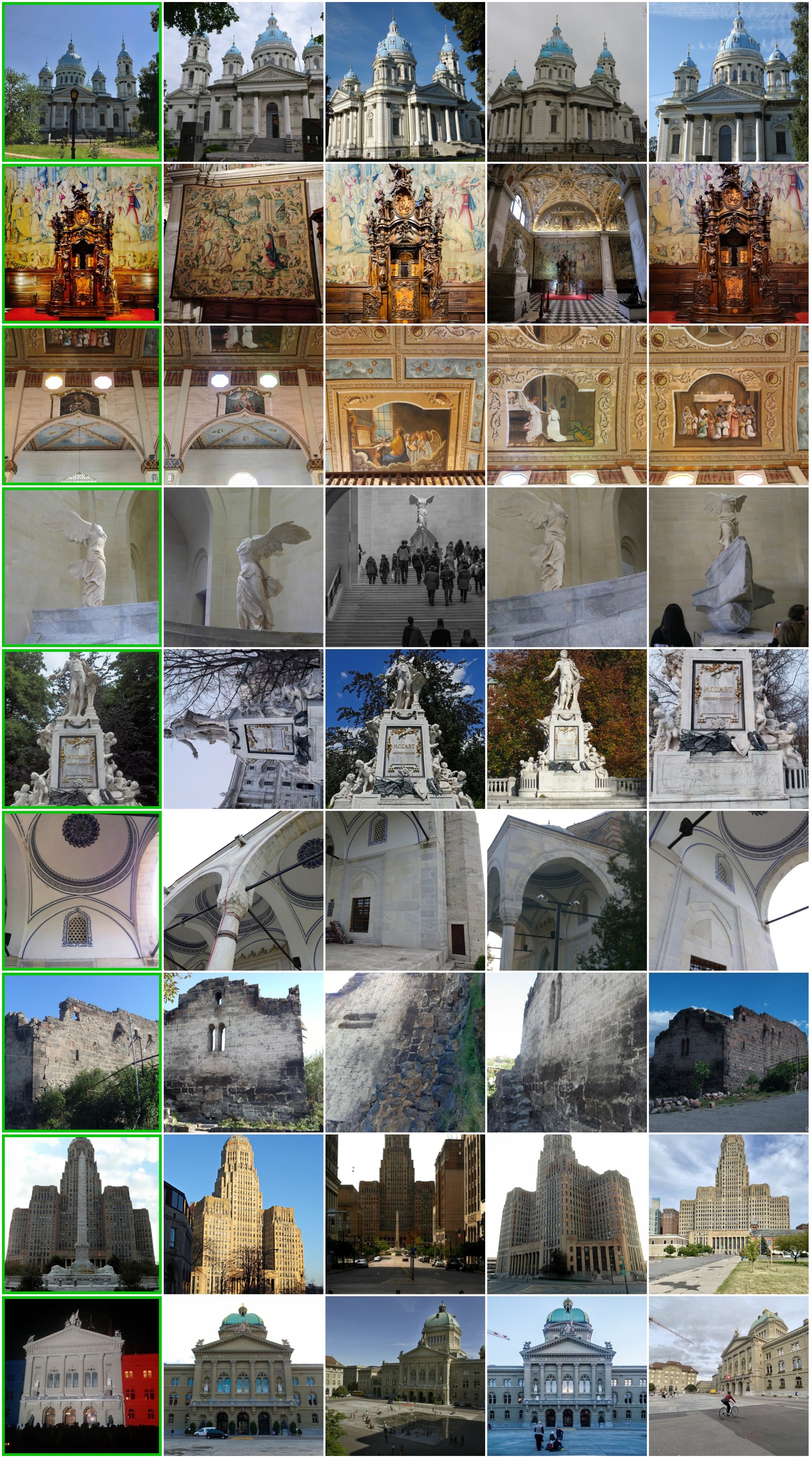}
    \caption{Samples with 4 source views}
    \label{fig:4v_1}
\end{figure}

\begin{figure}
    \centering
    \includegraphics[width=0.9\linewidth]{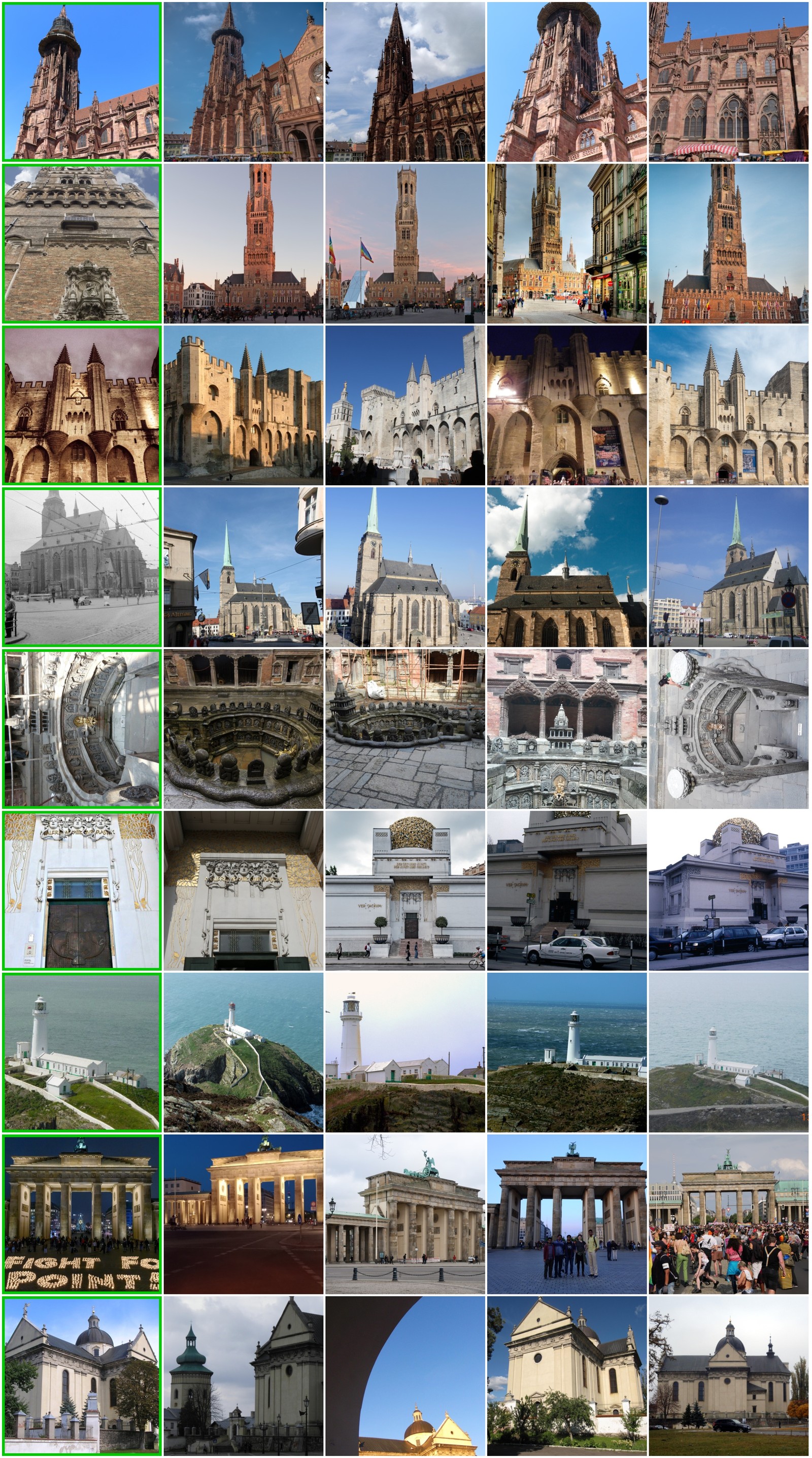}
    \caption{Samples with 4 source views}
    \label{fig:4v_2}
\end{figure}

\begin{figure}
    \centering
    \includegraphics[width=\linewidth]{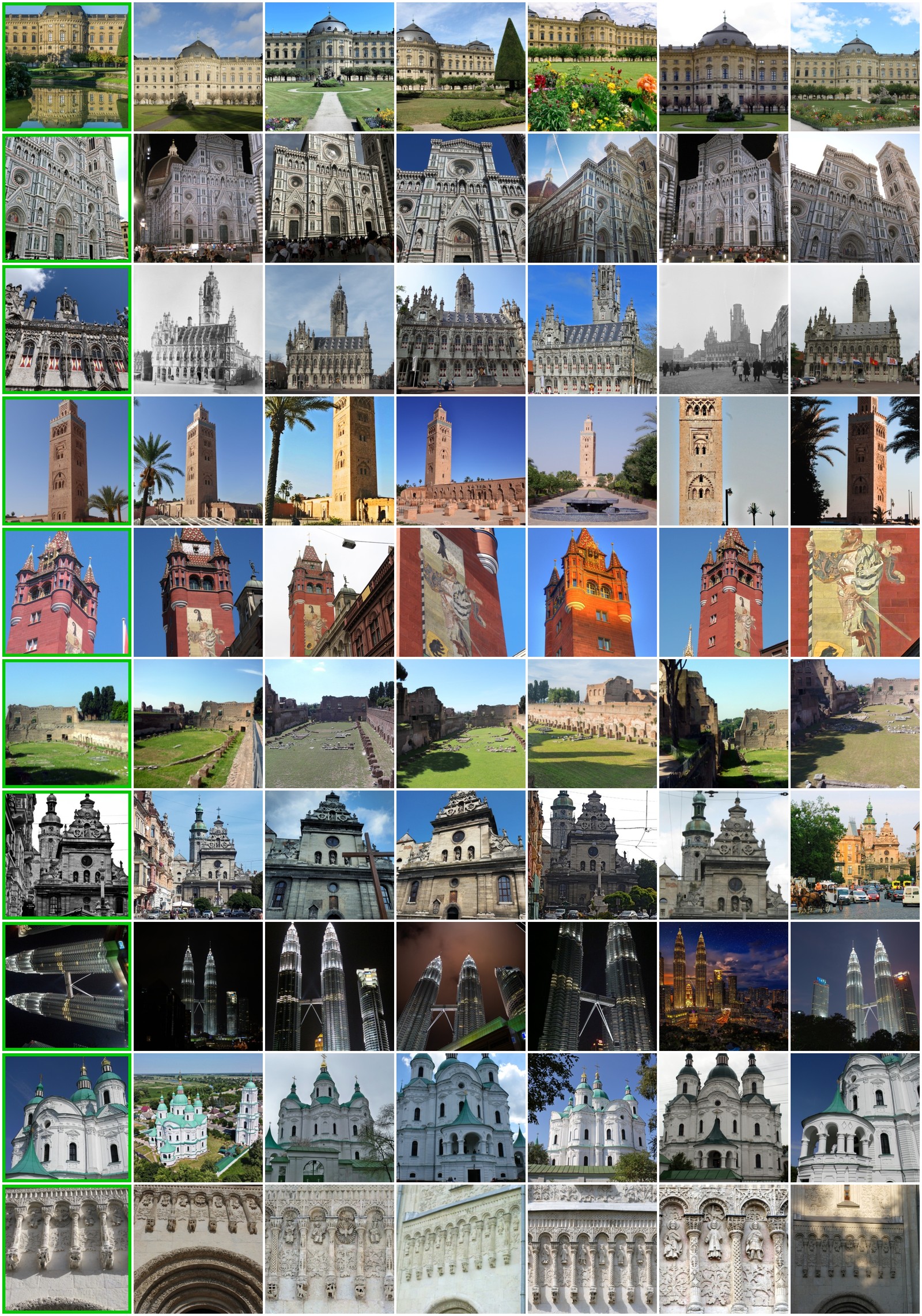}
    \caption{Samples with 6 source views}
    \label{fig:6v_1}
\end{figure}

\begin{figure}
    \centering
    \includegraphics[width=\linewidth]{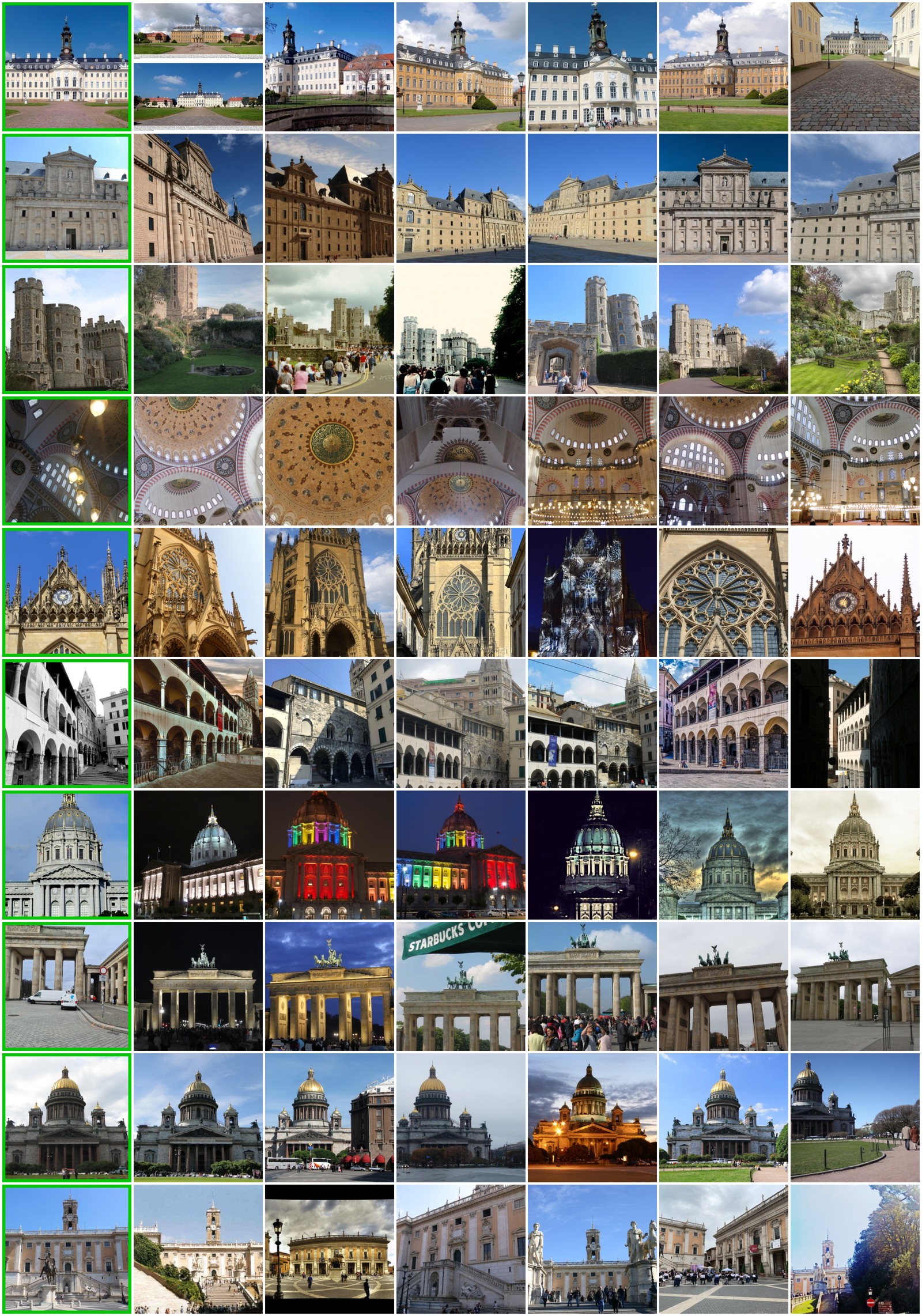}
    \caption{Samples with 6 source views}
    \label{fig:6v_2}
\end{figure}

\begin{sidewaysfigure}
    \centering
    \includegraphics[width=\linewidth]{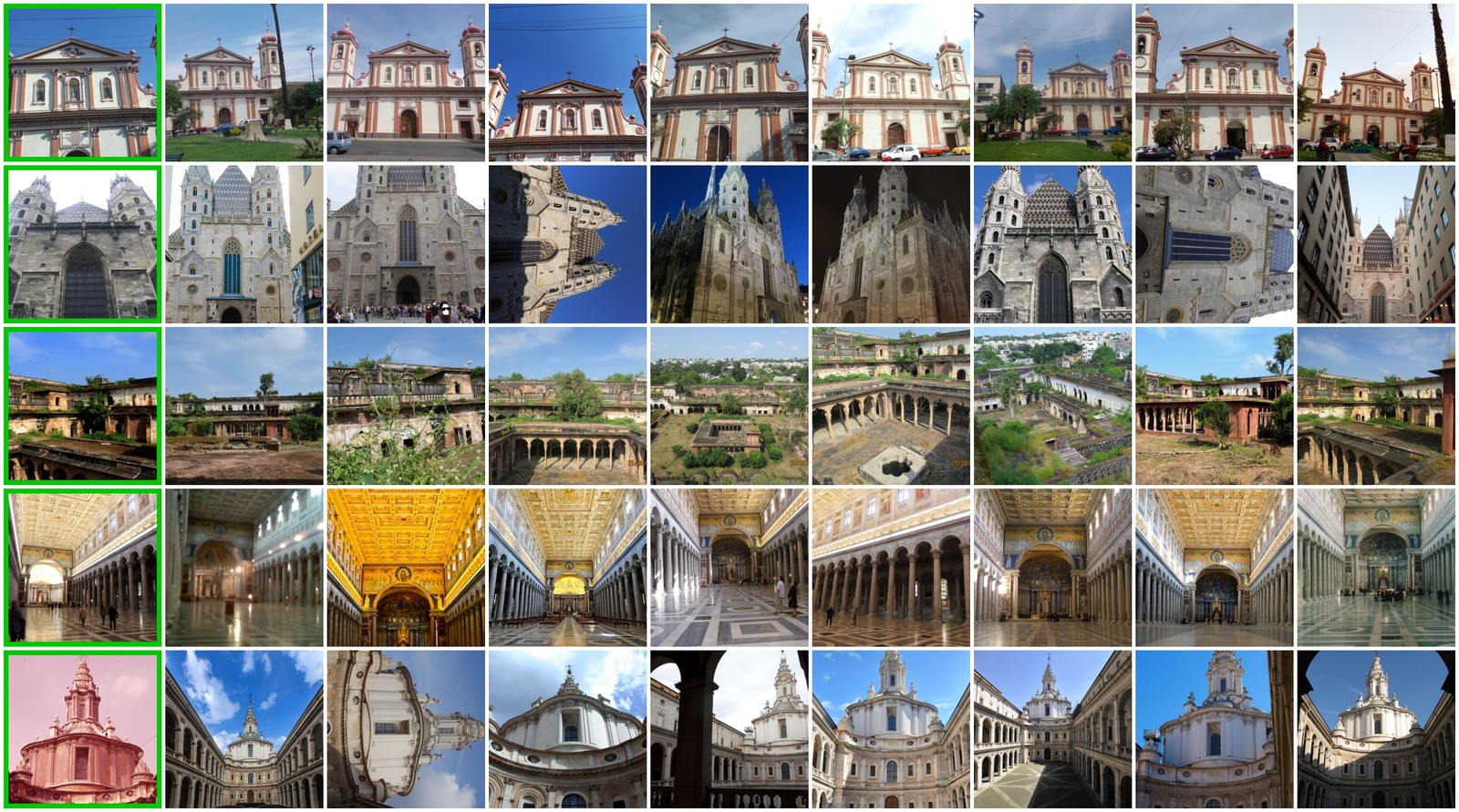}
    \caption{Samples with 8 source views}
    \label{fig:8v_1}
\end{sidewaysfigure}

\begin{sidewaysfigure}
    \centering
    \includegraphics[width=\linewidth]{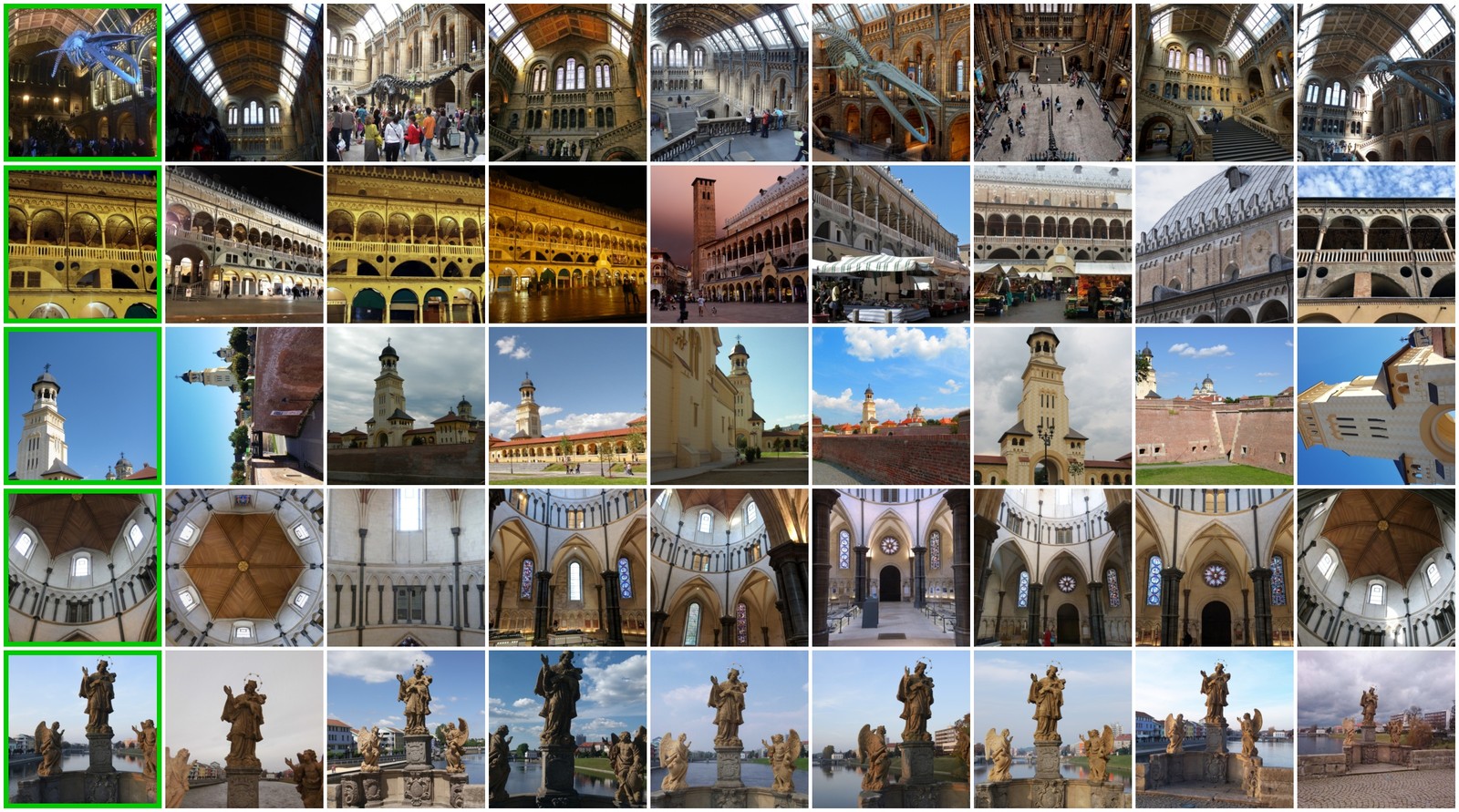}
    \caption{Samples with 8 source views}
    \label{fig:8v_2}
\end{sidewaysfigure}

\begin{sidewaysfigure}
    \centering
    \includegraphics[width=\linewidth]{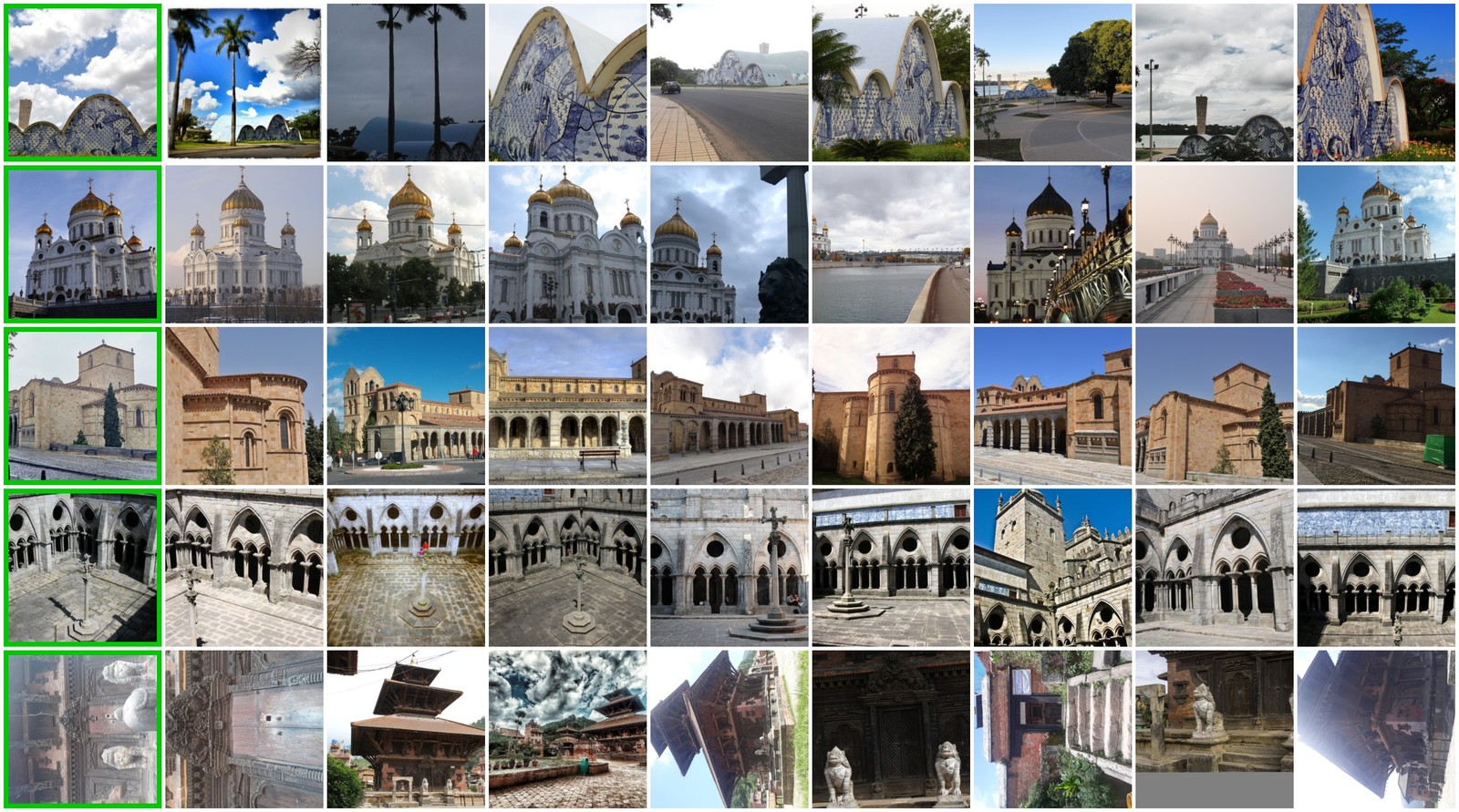}
    \caption{Samples with 8 source views}
    \label{fig:8v_3}
\end{sidewaysfigure}

We provide a few samples of the dataset with with four, six and eight source views in Figures~\ref{fig:4v_1}--\ref{fig:8v_3}. The target view is marked with a green border.

\end{document}